\documentclass[journal]{IEEEtai}

\usepackage[colorlinks,urlcolor=blue,linkcolor=blue,citecolor=blue]{hyperref}

\usepackage{color,array}

\usepackage{graphicx}

\usepackage{amsmath,amssymb}

\newcolumntype{P}[1]{>{\raggedright\arraybackslash}p{#1}}


\newcommand{\stackhead}[1]{\begin{tabular}[b]{@{}c@{}}\rule{0pt}{2.6ex}#1\end{tabular}}

\begin{document}

\title{Explainable Hallucination Detection for Critical Token Identification Based on Log-probs}

\author{%
\begin{tabular}{@{}c@{\hspace{3em}}c@{\hspace{3em}}c@{}}
Zohaib Ehtesham & Tatiana Kalganova & Nikolaos Boulgouris \\
{\normalsize Brunel University of London} & {\normalsize Brunel University of London} & {\normalsize Brunel University of London} \\
{\normalsize Uxbridge, United Kingdom} & {\normalsize Uxbridge, United Kingdom} & {\normalsize Uxbridge, United Kingdom} \\
{\normalsize Zohaib.Ehtesham2@brunel.ac.uk} & {\normalsize Tatiana.Kalganova@brunel.ac.uk} & {\normalsize Nikolaos.Boulgouris@brunel.ac.uk} \\
 & {\normalsize (Corresponding author)} & \\
\end{tabular}

\thanks{This work has been funded by the European Union under the ELOQUENCE project (Grant Agreement No. 101135916). Views and opinions expressed are however those of the authors only and do not necessarily reflect those of the European Union or the European Commission. Neither the European Union nor the granting authority can be held responsible for them.}}

\markboth{Preprint}
{Zohaib Ehtesham \MakeLowercase{\textit{et al.}}: Explainable Hallucination Detection for Critical Token Identification Based on Log-probs}

\maketitle

\begin{abstract}
Hallucination scores for Large Language Model (LLM) outputs indicate whether a response is likely hallucinated, but do not explain why, i.e.,   a scalar score provides no insight into which tokens in the response drove that judgement. Prior work for hallucination detection  used generation-time log-probabilities  and evaluated feature importance only in aggregate, across an entire dataset. In our work,  we show that hallucination assessment for an individual LLM response can be explained at the level of its own tokens, and the critical tokens that have primarily contributed to the hallucination decision can be identified. We identify such tokens by training a recurrent network to predict hallucination using generation-time log-probability features,  and then we apply SHAP and LIME to the trained network to obtain instance-level, token-level explainability attributions for individual responses.  These explanations reveal the specific words (critical tokens) whose log-probability patterns drive the classifier's hallucination decision, and for single-word errors they coincide with the annotated hallucinated words, offering a systematic way to identify which tokens contributed most critically to a given LLM  response. Our experimental results show that explanation of hallucination predictions is achievable at the level of individual tokens for hallucinations with annotated spans, without access to model internals or repeated inference.
\end{abstract}

\begin{IEEEImpStatement}
LLM-generated content is increasingly used in settings where users
cannot easily verify factual accuracy themselves, yet existing
hallucination checks typically require human review or reference text
that may not exist for open-ended queries. This work shows that a
model's own token-level confidence, available at negligible extra
cost during generation, carries a genuine relationship with
hallucination. This relationship is strong enough to train a small probe model on
and interrogate with standard interpretability tools in place of the
LLM itself. Practitioners building lightweight trust filters can use
this to surface specific spans worth human review at negligible
additional cost, understanding that it identifies
\textit{where} to look rather than confirming \textit{whether} a
response is correct. More broadly, localising errors to specific
tokens is a necessary precondition for models that could eventually
monitor and correct their own output -- the errors must first be
locatable before they can be addressed, a capability this work
demonstrates for single-word errors.
\end{IEEEImpStatement}


\section{Introduction}
\IEEEPARstart{L}{arge} language models (LLMs) frequently generate
confident, fluent hallucinations that appear indistinguishable at the
surface level from confident, correct answers. Most hallucination
detectors return a single scalar verdict for a response as a whole,
giving no insight into \textit{which} tokens drove that judgement.
Directly attributing such a verdict back to individual tokens using
standard interpretability methods (e.g.\ SHAP, LIME) is possible at
small scale~\cite{haq2026shaplime}, but its per-response cost makes it
impractical at the scale of a large training corpus.

Most directly relevant to this work, Shapiro et al.~\cite{shapiro2026halt}
(HALT) detect hallucinations from generation-time log-probabilities alone. Its authors additionally examine which input features the trained model relies on – but only in aggregate, computing mean absolute gradient-times-input contributions over the validation split of HUB, their multi-domain benchmark. They also report an incremental feature ablation, adding engineered features one at a time to the raw log-probabilities, in which the largest step in overall F1 comes from the entropy over alternative tokens (0.618 to 0.647). Both analyses describe the detector at the dataset level; neither identifies which of its own tokens drove its own hallucination score for a given response.
In the present paper, we address the gap in the existing literature and show that it is possible to achieve instance-level critical token identification over a log-probability based hallucination classifier. Specifically, we use SHAP and LIME to identify tokens that plausibly relate to a  hallucination assessment. In addition, we explain when critical token identification holds up  or  breaks down, and explore whether hallucinated and clean sentences yield distinguishable attribution patterns.

For the purpose of identifying critical tokens, we build on HALT's log-probability feature family, evaluated on
FAVA~\cite{fava2024} -- a sentence-level, span-annotated hallucination
benchmark and constituent dataset of HALT's own HUB. We compare several feature configurations and recurrent architectures rather than assuming any single one in advance (Section \ref{sec:methods}). We treat classification performance not as the object of interest but as a validity check: a model at chance level would yield SHAP and LIME attributions with no meaningful connection to hallucination, so exceeding chance is what licenses the attributions that follow. Once the best-performing configuration is identified, we apply SHAP and LIME directly to that model, as applying explainability methods to   the underlying LLM would be impractical. In this way, we obtain instance-level, token-level attributions for individual responses, in contrast to HALT’s dataset-level, feature-level attribution, evaluated on both FAVA’s binary hallucination label and its six fine-grained hallucination types. Figure~\ref{fig:pipeline}
gives an overview of the full pipeline of our system, including the explainability branch that distinguishes our approach from HALT’s. 
The paper is organized as follows. Section \ref{sec:related} discusses prior work. Section \ref{sec:methods} describes our explainability approach for the identification of critical tokens based on log probabilities. Experimental results are presented in Section \ref{sec:results_full}.  The proposed methodology and the achieved results are discussed in Section \ref{sec:discussion}. Finally, Conclusions are drawn in Section \ref{sec:conclusion}.
 
\section{Related Work}
\label{sec:related}

\subsection{Prior Works on Hallucination Detection}
Hallucination detectors differ mainly in the evidence they deploy at inference
time. Reference-based methods verify a response against external
evidence: FActScore~\cite{min2023factscore} splits long-form text into
atomic facts and checks each against a knowledge source,
SAFE~\cite{wei2024longform} uses a search-enabled LLM to rate each fact,
and FAVA~\cite{fava2024} retrieves evidence to detect and edit typed
hallucination spans. MiniCheck~\cite{tang2024minicheck} shows that a
small fine-tuned checker can reach GPT-4-level accuracy when verifying
claims against grounding documents, at far lower cost. Self-verification
methods such as Chain-of-Verification~\cite{dhuliawala2024chain} instead
have the model plan and answer its own verification questions before
revising its response. These methods give fine-grained verdicts but
need retrieval or several additional model calls per response, and
reference-based methods also depend on the relevant evidence being
available.

A separate line of work sidesteps generation-time signals entirely.
SelfCheckGPT~\cite{manakul2023selfcheckgpt} and semantic
entropy~\cite{kuhn2023semantic,farquhar2024semantic} detect unreliable generation by
sampling a response multiple times and measuring consistency across
samples, at the cost of repeated inference. Lin et
al.~\cite{lin2024generating} show that the semantic dispersion of
sampled responses alone predicts response quality for black-box models,
again at the cost of multiple generations. SAPLMA~\cite{azaria2023saplma}
instead classifies hidden-layer activations, requiring access to model
internals that are unavailable behind an inference API.
INSIDE~\cite{chen2024inside} combines the two ideas, measuring the
consistency of several sampled responses in the model's hidden-state
embedding space, while semantic entropy probes~\cite{kossen2024semantic}
approximate semantic entropy from the hidden states of a single
generation, removing the sampling cost. Lookback
Lens~\cite{chuang2024lookback} detects contextual hallucinations from
the ratio of attention paid to the provided context versus newly
generated tokens. Later probing work finds that the truthfulness signal
is concentrated in the tokens of the exact answer and that such probes
generalise poorly across datasets~\cite{orgad2025llms}, and token-level
probes trained on entity labels can flag hallucinated entities in
long-form text as it is generated~\cite{obeso2025realtime}. Both families
of method report strong detection performance, but neither is
compatible with a single forward pass over a closed-weight model, and
neither produces an explanation of the prediction beyond the scalar
score itself. The signal we use -- generation-time log-probabilities
-- requires neither repeated sampling nor internal access.

\subsection{Logprob-Based Signals for Hallucination Detection}
Token-level probability signals have been used before as a cheap,
single-pass alternative to sampling-based hallucination detection.
Token-level uncertainty can also be aggregated into claim-level scores
for fact-checking, as in Claim Conditioned
Probability~\cite{fadeeva2024factchecking}.
Quevedo et al.~\cite{quevedo2024} extract four aggregate
log-probability statistics per response -- minimum and average token
probability, the largest deviation between the evaluator's top-token
probability and that of the generated token, and the smallest
probability spread across the vocabulary -- and feed them to a logistic regression or shallow neural
classifier, treating each response as a single feature vector rather
than a sequence and, in several configurations, using a separate
evaluator model to score text generated by a different model.

Most directly relevant to this work, Shapiro et al.~\cite{shapiro2026halt}
(HALT) model logprob sequences -- the top-20 per-step token
log-probabilities combined with five engineered uncertainty features
(average log-probability, a rank-based decisiveness proxy, and three
entropy variants), 25 dimensions per timestep in total -- with a
bidirectional GRU, trained as a binary hallucination classifier on
HUB, a large multi-domain benchmark they also introduce. HALT
outperforms both aggregate-statistic baselines and
Lettuce~\cite{kovacs2025lettucedetect}, a much
larger fine-tuned encoder, on overall macro-F1 across HUB -- achieving this while
using about $30\times$ fewer parameters. We adopt
HALT's feature set, benchmark, and binary target directly as the
empirical foundation of this work. Critically, HALT's authors also
examine which input features the trained model relies on, computing
gradient-times-input contributions -- but these are averaged over
HUB's validation split, yielding
only dataset-level statements (e.g.\ which of the 25 feature
dimensions matter most, on average). This aggregation is explicit in
their released implementation, where both the batch and time
dimensions are collapsed before any importance score is reported.
No result in their attribution analysis isolates a single response and
identifies which of \textit{its own} tokens drove \textit{its own}
prediction. Section~\ref{sec:crossllm} evaluates this paper's
FAVA-trained classifier~\cite{fava2024} on FavaBench.

Bar-Shalom et al.~\cite{barshalom2026losnet} retain the sorted top-$k$
probabilities of the next-token distribution at every generation step
(by default $k = 1000$) and use a transformer encoder, for binary classification, with no
attribution analysis. Verbalized confidence has separately been shown
to be miscalibrated relative to a model's internal
probabilities~\cite{xiong2024uncertainty}. Across this line of work,
the common pattern is a single scalar prediction per response, with
attribution -- where attempted at all -- restricted to dataset-wide
feature importance rather than any individual response's own tokens.
Token-level uncertainty scores such as CCP~\cite{fadeeva2024factchecking}
are closer in granularity, but they score the generating model's
confidence rather than explain a trained detector's decision.

Token- and span-level labels have also been studied directly.
HaDeS~\cite{liu2022hades} defines a reference-free, token-level detection
task on perturbed Wikipedia text, and RAGTruth~\cite{niu2024ragtruth}
annotates naturally generated retrieval-augmented responses at the word
level. These resources train detectors to predict which tokens are
hallucinated; in those systems, FAVA's annotated spans are used instead to test
whether the attributions of a sentence-level detector point to those tokens.

\subsection{Proxy Models and Sequence Attribution}
Applying SHAP or LIME directly to an autoregressive LLM, rather than to
a lightweight proxy, is possible at small scale: Haq et
al.~\cite{haq2026shaplime} apply SHAP (via KernelExplainer) and LIME
directly to the next-token probability of GPT-3.5, LLaMA-2-13B, and
Falcon-40B, aggregating attribution into a response-level
``Hallucination Score'' evaluated on 817 TruthfulQA questions and 400
QAGS summaries. Their own reported per-response cost (1.5--3\,s under
perturbation-based attribution) is prohibitive at the scale of FAVA's
training corpus used here (Section~\ref{sec:methods}), motivating our
use of a small recurrent model as an explainable stand-in instead.
More importantly, their evaluation validates the Hallucination Score
only at the response level (TruthfulQA) or sentence level (QAGS)
against a binary factuality label; the tokens contributing to that
score are identified automatically via named-entity recognition and
lexical heuristics, not against annotated hallucination spans;
their token-level diagnostic (Token Attribution Error) measures how far
factual-token attributions deviate from a mean profile estimated on
factual instances, and no result in their paper measures whether the attribution
actually ranks the \textit{correct} tokens above clean ones within a
response -- a token-level heatmap (their Fig.~10) is an
illustrative example, not a systematic evaluation. This leaves open
the possibility that a correct response-level score coexists with
attribution mass that does not localise to the true hallucinated
span. Section~\ref{sec:lime_span} of this paper addresses exactly
that question, measuring LIME's token-level localisation against
FAVA's ground-truth annotated spans directly, per error type, and
this evaluation is a distinguishing feature of the present work.

This design pattern --
training a lightweight, fully differentiable proxy so that standard
interpretability tools become tractable -- has been validated
independently in recent work applying proxy models to black-box LLM
interpretability~\cite{proxy2025blackbox} and in surrogate modelling
that approximates an LLM's latent knowledge space through structured
prompting to audit its encoded medical associations and
biases~\cite{surrogate2025medical}, though neither applies the pattern
to generation-time confidence signals or to hallucination attribution
specifically. For the attribution step itself, we build on two
methods with different mechanisms. SHAP~\cite{lundberg2017shap} is
applied via a GradientExplainer approach grounded in Integrated
Gradients~\cite{sundararajan2017integrated}; LIME~\cite{ribeiro2016lime}
is applied via its standard perturbation-based local surrogate
procedure, independent of gradients. We attribute predictions via
gradients (for SHAP) and local perturbation (for LIME) rather than
attention weights, following evidence that attention weights do not
always correspond to the features a model relies
on~\cite{jain2019attention}, a claim that has itself been
contested~\cite{wiegreffe2019attention} and that we treat as motivation
rather than settled fact. Notably, this positions our approach
differently from HALT's own gradient-times-input analysis: both use a
gradient-based attribution mechanism, but HALT aggregates it into a
single dataset-wide summary, whereas we report it per response.

\begin{table*}[t]
\centering
\caption{Comparison with related logprob-based and black-box hallucination detection methods.}
\label{tab:related-work-summary}
\footnotesize
\renewcommand{\arraystretch}{1.3}
\begin{tabular}{|p{2.3cm}|p{2.6cm}|p{2.6cm}|p{2.9cm}|p{2.6cm}|p{2.9cm}|}
\hline
\textbf{Capability} & \textbf{Quevedo et al.~\cite{quevedo2024}} & \textbf{Shapiro et al.~\cite{shapiro2026halt}} & \textbf{Bar-Shalom et al.~\cite{barshalom2026losnet}} & \textbf{SelfCheckGPT~\cite{manakul2023selfcheckgpt}} & \textbf{This Work} \\
\hline
Signal Type & Aggregate logprob statistics & Top-20 logprob sequence + 5 engineered features & Sorted top-$k$ next-token distribution sequence & Multiple stochastic samples & Four configurations compared: log-probability difference vector, HALT features, raw top-20, and combinations (20--45 dims) \\
\hline
Model Access & Logprobs only\footnotemark[1] & Logprobs only & Logprobs only & Text only & Logprobs only \\
\hline
Architecture & Logistic regression / shallow neural network & Bidirectional GRU & Transformer & N/A (sampling-based) & Six architectures compared: GRU, BiGRU, LSTM, BiLSTM (mean pooling) and BiGRU/BiLSTM with attention \\
\hline
Task & Binary classification & Binary classification & Binary classification (hallucination and contamination) & Binary classification & Binary classification + multi-label (6 hallucination types) \\
\hline
Supervision & Binary benchmark labels & Binary benchmark labels (HUB) & Binary benchmark labels & None (consistency-based) & Binary + multi-label span annotations (FAVA, a HUB constituent dataset) \\
\hline
Inference Cost & Single pass & Single pass & Single pass & Multiple generations (e.g.\ 20 samples) & Single pass \\
\hline
Attribution Method & None & Gradient $\times$ Input & None & None & SHAP (GradientExplainer) + LIME (perturbation-based) \\
\hline
Attribution Granularity & N/A & \textbf{Dataset-level only} (feature importance averaged across all responses) & N/A & N/A & \textbf{Feature-level and instance-level} (per-response, per-token), SHAP and LIME each at both levels \\
\hline
Explains Which Tokens Drove \emph{This} Response's Score & No & No & No & No & \textbf{Yes} \\
\hline
\end{tabular}
\footnotetext[1]{Quevedo et al.\ optionally use a separate ``evaluator'' LLM to force-decode and score text generated by a different ``generator'' LLM; this still requires only logprob access, not internal weights.}
\end{table*}

\subsection{Positioning}
Table~\ref{tab:related-work-summary} summarises the gap addressed by this work. Existing logprob-based methods are binary and, where
attribution is attempted at all, restrict it to dataset-wide feature
importance rather than any individual response's own tokens; methods
that avoid logprobs entirely trade this simplicity for repeated
inference or internal model access. To the best of our knowledge, no existing method produces
token-level attribution at the level of an individual response's own
prediction. Token-level detectors and uncertainty
scores~\cite{liu2022hades,fadeeva2024factchecking,obeso2025realtime}
predict which tokens are hallucinated, but none explains which tokens drove a
detector's own sentence- or response-level decision. This work does not aim to improve on HALT's detection accuracy.
Building on HALT's log-probability features (Section~\ref{sec:methods})
and evaluating on FAVA, part of HALT's HUB benchmark, it asks whether
individual predictions, for both binary and multi-label hallucination
detection, can be explained at the level of their own tokens, and where
that explanation breaks down (Section~\ref{sec:lime_span}). Published results from other methods evaluated
on FAVA's own benchmark, FavaBench, are reported alongside this
paper's own FavaBench evaluation in Section~\ref{sec:favabench-baselines},
once that evaluation itself has been presented
(Section~\ref{sec:crossllm}).

\section{Critical Token Identification Methodology}
\label{sec:methods}

\begin{figure}[t]
\centering
\includegraphics[width=\columnwidth,height=0.9\textheight,keepaspectratio]{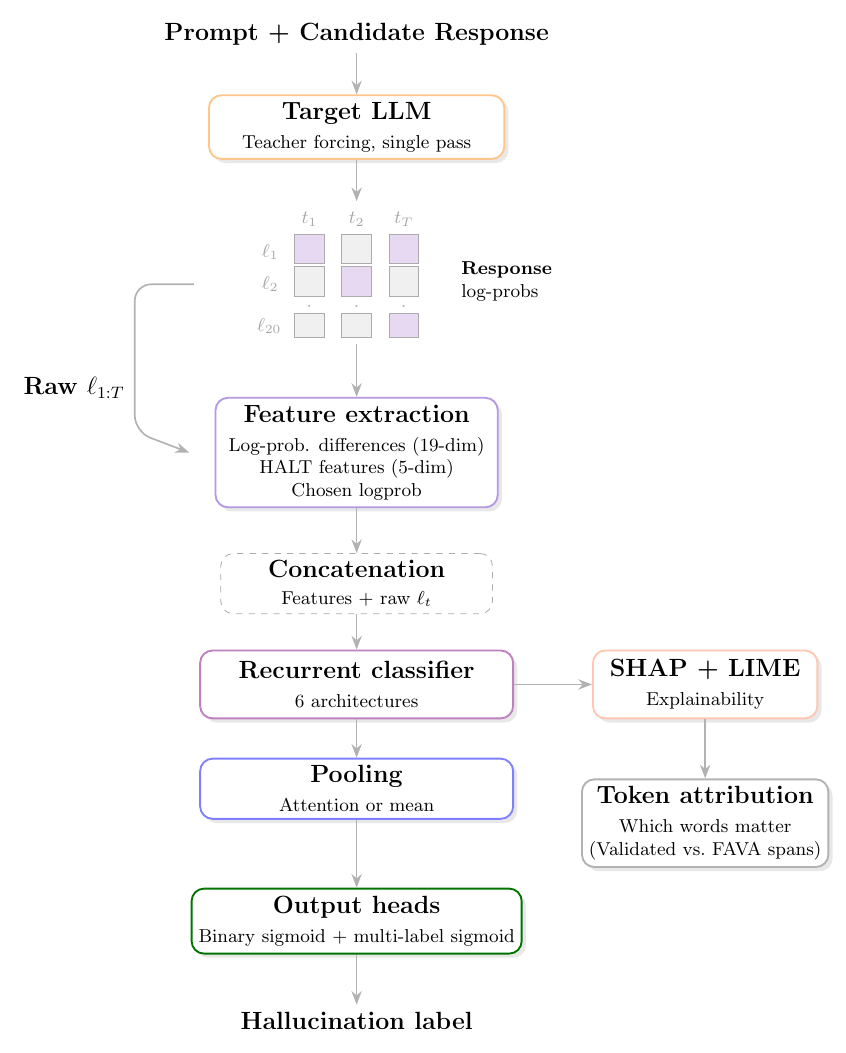}
\caption{Pipeline overview. The system extracts response log-probs
$\ell_{1:T}$ from the target LLM via teacher forcing. The matrix
visualizes tokens $t_1 \ldots t_T$ against the top-20 log-probs
$\ell_1 \ldots \ell_{20}$ at each position. These are concatenated
with engineered features -- a log-probability difference vector, the chosen-token
log-probability, and HALT's five features -- and processed by a
recurrent classifier, compared across six architectures. Pooled
outputs feed binary and multi-label heads producing a hallucination
score, while the same trained classifier is separately explained via
SHAP and LIME to produce feature-level and token-level attributions, validated against
FAVA's ground-truth spans.}
\label{fig:pipeline}
\end{figure}

Figure~\ref{fig:pipeline} summarises the full pipeline described in
this section, from teacher-forced ~\cite{williams1989learning} feature extraction through the
recurrent classifier to the SHAP and LIME attribution branch
detailed in Section~\ref{sec:attribution}; the recurrent classifier
itself builds directly on HALT's own feature family and architecture
family (Section~\ref{sec:related}), and the pipeline's novel
components -- the log-probability difference vector, the multi-label head, and, centrally,
the explainability branch and its ground-truth validation -- are
identified explicitly where they are introduced below.

\subsection{Dataset and Token-Level Feature Extraction}

The proposed framework is evaluated on FAVA (FAct Verification with
Augmentation)~\cite{fava2024}, which provides 30,073
Wikipedia-grounded LLM responses with fine-grained, span-level
hallucination annotations. We operate at \textit{sentence level}:
each sentence within a response is treated as an independent
classification unit. Hallucinated response text is reconstructed by
retaining \texttt{<delete>} span content and discarding
\texttt{<mark>} corrections, and responses are split into sentences
using \texttt{nltk.sent\_tokenize}. Sentence-level labels are then
assigned by parsing the raw FAVA annotation into a sequence of tagged
and untagged spans and tracking each span's position in this
reconstructed text; a sentence receives a given hallucination type if
its own token span overlaps that type's recorded annotation span.
This overlap-based procedure is necessary because the paired
annotation types (entity, relation, contradictory) interleave the
original and corrected text mid-sentence, so a plain substring search
for the sentence text within the raw annotation is unreliable for
these three types. This yields 164,029 sentences across the 30,073
responses (57.7\% hallucinated, 42.3\% clean).

Token-level log-probabilities are extracted via teacher forcing,
following the approach used by HALT~\cite{shapiro2026halt}. Let's assume $(p = p_1, \ldots, p_L)$ prompt $p$ and a candidate response $r = (r_1, \ldots, r_M)$, where $L$ and $M$ are the number of tokens in the respective sequences, we concatenate them into a single input sequence and perform a single
forward pass through the language model $\mathcal{M}_\theta$:
$$[p_1, \ldots, p_L, r_1, \ldots, r_M] \xrightarrow{\mathcal{M}_\theta} \text{logits}.$$
For each response token position $i$, the logit at position
$L+i-1$ predicts token $r_i$. We extract $\text{\emph{chosen\_logprob}}_i =
\log p_\theta(r_i \mid p, r_{<i})$, i.e., the log-probability of the
\textit{actual} response token under the model. Unlike greedy
generation, where the selected token is always at the top of the rank, teacher
forcing allows $r_i$ to occupy any rank, making this a direct
measure of how strongly the model agrees with the candidate text as
written, rather than with text it would have generated itself. We
additionally extract the top-20 log-probabilities
$[\log p_{\theta,1}, \ldots, \log p_{\theta,20}]$ at each position,
capturing the full local shape of the model's predictive
distribution.

\subsection{Feature Engineering}
\label{sec:features}

For each sentence, teacher forcing ~\cite{williams1989learning} yields a matrix
$X \in \mathbb{R}^{M \times 45}$, where $M$ is the number of tokens
in the sentence. We compare four feature configurations derived from
this matrix. These are explained below.

\textbf{Base vector (20 features).} The log-probability of the chosen token
is combined with a 19-dimensional \textit{log-probability difference
vector} $\mathbf{g} = [g_1, \ldots, g_{19}]$ (called the gap vector
in~\cite{ehtesham2026rank}), encoding the shape of the top-20
distribution as consecutive differences,
$g_j = \log p_{\theta,j} - \log p_{\theta,j+1}$ for
$j = 1, \ldots, 19$. Its elements $g_1, \ldots, g_{19}$ appear in
tables and figures as \texttt{gap\_1\_2}, \ldots, \texttt{gap\_19\_20}. A sharp drop after rank 1 indicates that the top choice is a confident,
unambiguous prediction while a shallow, gradual decay indicates
competition between alternatives.

\textbf{Vector + Engineered (25 features).} This feature set appends five
engineered features from HALT: average log-probability across the
top-20 ($\text{AvgLogP}$); a rank proxy (the 0-indexed rank of the
chosen token); overall entropy over the renormalised top-20
distribution ($H_\text{overall}$); alternatives-only entropy
excluding the chosen token ($H_\text{alts}$); and the temporal delta
of a \textit{binary} decision entropy computed only between the
chosen token and its single best alternative,
$$\Delta H_\text{dec}(t) = H_\text{dec}(t) - H_\text{dec}(t-1),$$
where $H_\text{dec}(t) = -[p_c \log p_c + (1-p_c)\log(1-p_c)]$ and
$p_c$ is the softmax probability of the chosen token relative to its
single strongest competitor. In our implementation, tokens outside the
top 20 ($0.9\%$ of tokens, mostly sentence-initial) are assigned a
rank proxy of 0 (rank 1); the value of \texttt{chosen\_logprob} is their true
log-probability. The proportion is similar in hallucinated and clean
sentences ($0.83\%$ and $1.01\%$), Therefore, this encoding is unlikely to
drive the attribution results.

\textbf{Base vector + Engineered + Raw Top-20 (45 features).} Appends the
uncompressed top-20 log-probabilities directly, giving the model
access to the full distributional shape without any compression.

\textbf{HALT (25 features).} Reconstructs HALT-L's
input vector, i.e.\ the raw top-20 log-probabilities and HALT's five
engineered features, providing a controlled ablation: any performance
difference between this configuration and the preceding 45-feature
configuration is attributable to our added features, since both use
the same architecture. Being HALT's own feature set rather than
ours, it is named plainly as HALT. One difference remains: HALT
places the selected token's log-probability first, then the top-19
alternatives~\cite{shapiro2026halt}; this configuration uses the
top-20 of the distribution defined above, and computes the engineered
features over those 20 values.

\subsection{Classifier Model Architecture}

All models share token-level input features of the same dimensionality
per configuration (Section~\ref{sec:features}) and a linear
classification head with dropout ($p_d=0.2$). We compare six recurrent
architectures, varying two independent design choices: cell type
(GRU vs.\ LSTM) and directionality (unidirectional vs.\ bidirectional),
with a further pooling variant (Attention) tested on top of
each bidirectional configuration: GRU, BiGRU,
BiGRUAttention, LSTM, BiLSTM, and
BiLSTMAttention. All these configurations use hidden size 128
(256-dimensional states when bidirectional). Non-attention variants
use mean pooling over the real token positions, i.e,\ a
masked mean of the hidden states; the two
Attention variants instead learn a scalar score per timestep (a single
linear scoring layer) and take
a weighted sum over the sequence, allowing the model to concentrate on
the most informative token positions rather than averaging uniformly.

Rather than assuming any single architecture is preferable, we test all
six across all four feature configurations, following HALT's own
approach to justifying architecture choices empirically (their
GRU-vs-LSTM-vs-RNN comparison) rather than by a priori argument. The
best-performing (architecture, feature configuration) combination on
the validation metric (Section~\ref{sec:results}) is used as the
primary model for the SHAP and LIME attribution analysis in
Section~\ref{sec:attribution}.

The binary head produces a single sigmoid output, trained with
binary cross-entropy loss. A separate multi-label head produces six
sigmoid outputs, one per FAVA hallucination type (entity, relation,
contradictory, invented, unverifiable, subjective), trained as the
sum of six independent binary cross-entropy terms.

Each sentence is represented as a multi-label binary vector over
these six types. Labels are assigned at the sentence level by
aggregating FAVA's span-level annotations: if any annotated span
within a sentence carries type $t$, the sentence receives
$\text{label}_t = 1$. Types are treated as independent binary
classification targets, each with its own output head, rather than
as mutually exclusive classes. In this way, a single sentence carrying multiple
annotated types (Table~\ref{tab:label_cooccur}) is simply assigned
label 1 on each of those types simultaneously. This is also why
per-type performance is reported as six independent binary metrics
(Section~\ref{sec:results}) rather than as a single multi-class
metric.

\subsection{Training Setup}

Models are trained with Adam optimiser (learning rate $1\times10^{-3}$), batch
size 64, for up to 150 epochs with early stopping (patience 20
epochs, monitored on validation loss). Features are standardised
per-feature using statistics fitted on the training split only. Data
is split 70/15/15 (train/validation/test) with fixed seeds; the split
is performed at the \textit{response} level (grouping all sentences
from the same LLM response into the same fold), preventing leakage
from correlated log-prob patterns across sentences within a response.
All results are reported as \emph{mean $\pm$ population standard deviation}
(dividing by $N$) across 5 seeds.

\subsection{Evaluation and Baseline Comparison}
\label{sec:results}

The primary metric used is the Area under the Receiver Operating Characteristic Curve (AUC-ROC), with accuracy reported secondarily.
The four feature configurations are compared across all six classifier
architectures, yielding 24 configurations in total. The HALT feature
set reproduces HALT-L's input features only (up to the ordering
difference noted in Section~\ref{sec:features}). Cell type and
directionality can match HALT-L (a bidirectional GRU), but the rest of
the architecture does not: our variants use a 2-layer, hidden-128 GRU
with no input-projection stage and mean pooling, while HALT-L uses a
5-layer, hidden-256 GRU preceded by a LayerNorm and a 2-layer MLP
projecting its 25-dimensional input features to 128 dimensions, with
its own pooling mechanism~\cite{shapiro2026halt}. This configuration
is not task-matched to HALT-L:
HALT-L's reported AUROC of 61.3 on FAVA-Annotations (70.7 on
RAGTruth, for reference)~\cite{shapiro2026halt} is obtained at
\textit{response} granularity, with HALT-L trained on HUB's Chat,
Data-to-Text, Summarization and QA clusters (which include other
FAVA-derived data) and evaluated on the FAVA-Annotations test split, whereas our
models operate at \textit{sentence} granularity, in-distribution. The
two settings measure different tasks, and this configuration's role
is to isolate the effect of our added features relative to HALT's
input features within our own architecture, not to claim a numerical improvement over
HALT-L's reported figure. For the multi-label
task, we report per-type AUC-ROC across all six hallucination
categories plus a macro-average, testing whether
features based on log-probs are more sensitive to factual errors (entity, relation,
contradictory) than to soft, fluent errors (unverifiable, subjective)
that may carry high model confidence despite being unfaithful.

\subsection{Interpretability via SHAP and LIME}
\label{sec:attribution}

Our aim is too understand which input features and token positions drive the
model's hallucination predictions -- at the level of an individual
response, rather than aggregated across the dataset. To this end, two complementary attribution methods are applied to the
best-performing feature configuration and architecture identified in
Section~\ref{sec:results}.

\textit{SHAP.} SHAP (SHapley Additive exPlanations) is applied via
GradientExplainer, which estimates Shapley values through sampled
interpolation paths between a background distribution and the input,
averaging gradients along each path -- an approximation grounded in
Integrated Gradients~\cite{sundararajan2017integrated,erion2021improving}. Because this
method operates purely through automatic differentiation, it applies
cleanly to our custom attention-pooling layer without requiring
architecture-specific support, unlike layer-wise propagation methods
(e.g.\ DeepSHAP), which require every operation in the forward pass
to be individually supported~\cite{lundberg2017shap,shrikumar2017learning}. Unlike HALT's own
Gradient$\times$Input attribution, which averages contributions over
HUB's validation split to
produce a single dataset-wide feature ranking, our SHAP attributions are computed per response; feature importance is reported aggregated over the 200 explained sentences, and per-token scores are used for localization. The background set (100
sentences) and the explained set (200 sentences) are both drawn from
hallucinated sentences only; inputs are standardised, and attributions
are averaged over real token positions and then over sentences.

\textit{LIME.} LIME (Local Interpretable Model-agnostic Explanations)
is applied per-sample: for a given sentence, perturbed versions of
its feature sequence are generated, each is passed through the
trained model, and a local linear surrogate is fit to the resulting
predictions. The output is a set of per-position importance weights,
valid locally around that specific input, indicating which token
positions most influenced the prediction for that sentence.

\textit{Binary head.} A single explanation pass is run over the
scalar output. Each method yields a per-feature importance vector (aggregated over sentences for the rankings reported) and a per-token importance vector, identifying which features and which token positions most strongly influenced the binary hallucination decision.

\textit{Multi-label head.} SHAP and LIME are run independently for
each of the six output heads, producing six separate
feature-importance vectors per response, one per hallucination type.
Running per-label rather than aggregating across heads is necessary
to test our hypothesis that factual hallucination types (entity,
relation, contradictory) are detected via different logprob signals
than soft types (unverifiable, subjective); aggregating across heads
would obscure any such distinction.

\textit{Cross-checks and stability.} SHAP and LIME are each applied to both
feature importance and token localization. For feature importance, SHAP is primary; LIME is also run at the
feature level, with each of the 45 features as one interpretable component,
switched off across all token positions of a sentence (set to its training
mean, i.e.\ zero after standardisation), using 300 perturbations on the 200
explained sentences. Absolute coefficients are averaged and ranked, and
agreement with SHAP is the Spearman correlation between the two rankings,
averaged over three LIME random seeds. For localization, LIME is primary;
token-level SHAP scores each token by the sum of its SHAP values over the 45
features, and we report both the signed sum and the sum of absolute values
alongside signed and absolute LIME coefficients, with the same token-AUC on
the same sentences and ground-truth spans. The comparison uses the targeted
evaluation set of Section~\ref{sec:span_method}; the label-specific heads are
scored only against spans of their own type. SHAP and LIME differ in
mechanism (gradient-based Shapley estimates versus local perturbation
surrogates), so agreement between them is a check on the attributions
themselves. For stability, SHAP is rerun on all five seeds with the same 100
background and 200 explained sentences, and we report the minimum, median and
maximum rank per feature with bootstrap 95\% confidence intervals (1000 resamples of the
explained sentences), plus a run with a balanced explained set (100 hallucinated
and 100 clean sentences). LIME localization is repeated on all five seeds and
with five LIME random seeds, and SHAP localization with five background draws, on fixed sentence sets. The reference runs (binary seed 2, multi-label
seed 4) are unchanged.

Case studies illustrating individual attribution behaviour are drawn
from the span-localization analysis below (Section~\ref{sec:span_method}),
selected as the best-, median-, and worst-scoring examples by
token-level AUC within the evaluated subset -- rather than an
arbitrary or hand-picked sample -- so that the illustrative examples
reported in Section~\ref{sec:results_full} are representative of a
characterised distribution rather than cherry-picked in either
direction.

\subsection{LIME Span Localization Against Ground Truth}
\label{sec:span_method}

The analyses in Section~\ref{sec:attribution} identify which \textit{features} drive predictions.
A stronger test is whether LIME's per-\textit{token} coefficients
correctly identify \textit{which words} in a sentence are actually
hallucinated. FAVA's paired annotation types (entity, relation,
contradictory) provide an explicit \texttt{<delete>} span marking the
hallucinated content; for each evaluable sentence, we construct a
binary ground-truth vector over token positions (1 if the token falls
inside an annotated erroneous span, 0 otherwise) and treat LIME's
per-token Ridge coefficients as a ranking score, computing AUC-ROC
between the two: 1.0 if every span token outranks every clean token,
0.5 at chance~\cite{deyoung2020eraser}. Unverifiable and subjective errors almost never have a
\texttt{<delete>} span inside their own tag, so there is no
type-specific ground-truth span to localize against, and the type
breakdowns cover entity, relation, and contradictory only (invented
spans exist but are not evaluated here); evaluable coverage is limited
accordingly. This analysis is run twice: once
using the shared binary head's attributions, and once using each
multi-label head's own attributions restricted to its own type, to
test whether a head trained specifically to detect one error type
localizes that type's span more precisely than the general-purpose
binary head does. The ground-truth mask covers every annotated \texttt{<delete>} span in the sentence; a type-matched variant, which scores each head only against spans inside its own type's tag, is reported as a robustness check (Table~\ref{tab:loc_methods}).

\subsection{Validity and Confound Checks}
\label{sec:validity_method}

Two checks assess whether these results reflect genuine
logprob structure rather than an artefact. First, a length-only
classifier (sentence length as the sole feature) is trained on the
same binary task, to rule out a sentence-length confound. Such a
confound led us to exclude the HaluEval QA subset~\cite{halueval2023},
which we initially considered as an additional dataset: its
hallucinated answers are on average $3.5\times$ longer than its correct
answers, so every feature set reaches near-perfect AUC
(Appendix~\ref{app:halueval}). Second, the
length of each hallucinated span is measured directly from FAVA's XML
annotations (\texttt{<delete>} content for paired types, full tag
content for unpaired types) and compared against per-label AUC, to
test whether hallucination span length -- rather than the semantic
factual/soft distinction hypothesised above -- better explains the
multi-label AUC ordering.

\section{Results}
\label{sec:results_full}

We first evaluate the detection performance of six recurrent
architectures and four feature configurations, on both binary
classification and multi-label classification of FAVA's six
hallucination types, and assess the contribution of each feature group,
since attributions are only meaningful if the classifier performs above
chance. We then verify that detection is not explained by sentence
length, and show that hallucination span length accounts for the
difference in difficulty between error types. Next, gradient
attribution, SHAP and LIME are applied to the best-performing model to
identify the features that drive its predictions, to test whether its
token-level attributions point to the annotated hallucinated words, and
to compare attributions between hallucinated and clean sentences; the
stability of these results across seeds and between SHAP and LIME is
then assessed. Finally, we evaluate transfer to out-of-distribution
data (FavaBench) and compare against published results on FAVA. All
results use the setup of Section~\ref{sec:methods}: teacher-forced
log-probability features, a 70/15/15 split at the response level (all
sentences from one LLM response in the same fold, to prevent leakage),
and the mean $\pm$ population standard deviation over five seeds.

\subsection{Dataset Statistics}

Table~\ref{tab:dataset_stats} summarises the sentence-level
FAVA dataset. Table~\ref{tab:label_prev} reports per-type prevalence;
sentences may carry more than one type simultaneously, though co-occurrence is
rare (Table~\ref{tab:label_cooccur}).

\begin{table}[!t]
\centering
\caption{FAVA Sentence-Level Dataset Statistics}
\label{tab:dataset_stats}
\begin{tabular}{lc}
\hline
Statistic & Value \\
\hline\hline
Total responses & 30{,}073 \\
Total sentences & 164{,}029 \\
Hallucinated sentences & 94{,}640 (57.7\%) \\
Clean sentences & 69{,}389 (42.3\%) \\
Avg.\ tokens per sentence & $22.85$ \\
Train / Val / Test (response-level split) & $\approx$114{,}820 / 24{,}604 / 24{,}605 \\
\hline
\end{tabular}
\end{table}

\begin{table}[!t]
\centering
\caption{Per-Type Prevalence and Median Span Length}
\label{tab:label_prev}
\begin{tabular}{lccc}
\hline
Type & Sentences & \% of Sentences & Median Span (words) \\
\hline\hline
entity & 19{,}652 & 12.0\% & 1 \\
relation & 19{,}063 & 11.6\% & 1 \\
contradictory & 15{,}834 & 9.7\% & 15 \\
unverifiable & 15{,}420 & 9.4\% & 14 \\
invented & 15{,}051 & 9.2\% & 19 \\
subjective & 14{,}534 & 8.9\% & 13 \\
\hline
\end{tabular}
\end{table}

\begin{table}[!t]
\centering
\caption{Label Co-Occurrence per Sentence}
\label{tab:label_cooccur}
\begin{tabular}{lcc}
\hline
Labels per sentence & Count & \% \\
\hline\hline
0 (clean) & 69{,}389 & 42.3\% \\
1 type & 89{,}899 & 54.8\% \\
2 types & 4{,}573 & 2.8\% \\
3 types & 163 & 0.1\% \\
4 types & 5 & $<$0.1\% \\
\hline
\end{tabular}
\end{table}

The median span length column in Table~\ref{tab:label_prev} anticipates
a finding developed fully in Section~\ref{sec:validity}: entity and
relation errors are typically single-word substitutions, while the
remaining four types span full clauses (13--19 words). The difference in span length
turns out to be the primary driver of per-label detection difficulty.

\subsection{Binary Classification}

We first test whether the classifier detects hallucination at the
sentence level. Table~\ref{tab:binary_auc} reports mean test AUC-ROC ($\pm$ population standard deviation across
5 seeds) for all six architectures across all four feature
configurations. HALT-L's AUROC of $0.613$ on
FAVA-Annotations~\cite{shapiro2026halt} is not directly comparable, as
it is obtained at response granularity with a different training mix
(Section~\ref{sec:results}). The best-performing
configuration is \textbf{BiGRU + vector\_eng\_raw}, at
$0.9265 \pm 0.0019$ (BiGRUAttention ties BiGRU exactly, at
$0.9265 \pm 0.0024$). At this architecture's fixed hidden size of 128
(Section~\ref{sec:methods}), a BiGRU classifier on a 45-dimensional
feature set has approximately 431K parameters, several orders of
magnitude smaller than FAVA's 7B-parameter fine-tuned editor
(Table~\ref{tab:favabench-baselines}).

\begin{table*}[!t]
\centering
\footnotesize
\caption{Binary Classification --- Test AUC-ROC (mean $\pm$ population standard deviation, 5 seeds). Best per row in \textbf{bold}.}
\label{tab:binary_auc}
\begin{tabular}{lcccc}
\hline
Architecture & base\_vector (20) & vector\_eng (25) & vector\_eng\_raw (45) & halt (25) \\
\hline\hline
GRU              & 0.9174 $\pm$ 0.0012 & 0.9187 $\pm$ 0.0014 & \textbf{0.9202 $\pm$ 0.0024} & \textbf{0.9202 $\pm$ 0.0017} \\
BiGRU             & 0.9239 $\pm$ 0.0021 & 0.9258 $\pm$ 0.0024 & \textbf{0.9265 $\pm$ 0.0019} & 0.9254 $\pm$ 0.0018 \\
BiGRUAttention    & 0.9240 $\pm$ 0.0027 & 0.9257 $\pm$ 0.0007 & \textbf{0.9265 $\pm$ 0.0024} & 0.9244 $\pm$ 0.0013 \\
LSTM              & 0.9182 $\pm$ 0.0025 & 0.9203 $\pm$ 0.0009 & \textbf{0.9227 $\pm$ 0.0028} & 0.9217 $\pm$ 0.0019 \\
BiLSTM            & 0.9216 $\pm$ 0.0012 & 0.9232 $\pm$ 0.0021 & \textbf{0.9260 $\pm$ 0.0018} & 0.9249 $\pm$ 0.0017 \\
BiLSTMAttention   & 0.9224 $\pm$ 0.0019 & 0.9240 $\pm$ 0.0018 & \textbf{0.9264 $\pm$ 0.0019} & 0.9244 $\pm$ 0.0013 \\
\hline
\end{tabular}
\end{table*}

Table~\ref{tab:binary_acc} reports the corresponding test accuracy as
a secondary metric.

\begin{table*}[!t]
\centering
\footnotesize
\caption{Binary Classification --- Test Accuracy (mean $\pm$ population standard deviation, 5 seeds). Best per row in \textbf{bold}.}
\label{tab:binary_acc}
\begin{tabular}{lcccc}
\hline
Architecture & base\_vector & vector\_eng & vector\_eng\_raw & halt \\
\hline\hline
GRU              & 0.8424 $\pm$ 0.0025 & 0.8433 $\pm$ 0.0025 & \textbf{0.8449 $\pm$ 0.0036} & \textbf{0.8449 $\pm$ 0.0036} \\
BiGRU             & 0.8489 $\pm$ 0.0019 & 0.8523 $\pm$ 0.0024 & \textbf{0.8532 $\pm$ 0.0021} & 0.8504 $\pm$ 0.0028 \\
BiGRUAttention    & 0.8505 $\pm$ 0.0037 & 0.8510 $\pm$ 0.0021 & \textbf{0.8530 $\pm$ 0.0024} & 0.8501 $\pm$ 0.0021 \\
LSTM              & 0.8439 $\pm$ 0.0029 & 0.8458 $\pm$ 0.0027 & \textbf{0.8489 $\pm$ 0.0035} & 0.8479 $\pm$ 0.0014 \\
BiLSTM            & 0.8474 $\pm$ 0.0023 & 0.8491 $\pm$ 0.0022 & \textbf{0.8527 $\pm$ 0.0031} & 0.8508 $\pm$ 0.0017 \\
BiLSTMAttention   & 0.8480 $\pm$ 0.0028 & 0.8510 $\pm$ 0.0026 & \textbf{0.8537 $\pm$ 0.0022} & 0.8496 $\pm$ 0.0017 \\
\hline
\end{tabular}
\end{table*}

Bidirectional models consistently outperform their unidirectional
counterparts across every feature configuration (e.g.\ BiGRU exceeds
GRU by $0.005$--$0.007$ AUC-ROC throughout). Attention pooling's
contribution makes no consistent difference: on the best feature set, BiGRU and
BiGRUAttention tie exactly ($0.9265$), while BiLSTMAttention
($0.9264$) and BiLSTM ($0.9260$) differ by less than one standard
deviation. We therefore do not find that attention pooling reliably
outperforms mean pooling once bidirectionality is already
accounted for; bidirectionality, not the choice of pooling mechanism,
is the architectural factor most consistently associated with higher
performance in this setting.

\subsection{Multi-Label Classification}

The multi-label task tests whether the same features also
distinguish the six hallucination types.
Table~\ref{tab:multilabel_grid} reports the macro-AUC of all six
architectures across all four feature configurations. The
best-performing combination is \textbf{BiGRU + vector\_eng\_raw}, at
$0.8952 \pm 0.0011$, the same combination as in the binary task.

\begin{table*}[!t]
\centering
\footnotesize
\caption{Multi-Label Classification --- Macro-AUC (mean $\pm$ population standard deviation, 5 seeds). Best per row in \textbf{bold}.}
\label{tab:multilabel_grid}
\begin{tabular}{lcccc}
\hline
Architecture & base\_vector (20) & vector\_eng (25) & vector\_eng\_raw (45) & halt (25) \\
\hline\hline
GRU              & 0.8771 $\pm$ 0.0007 & 0.8790 $\pm$ 0.0015 & 0.8788 $\pm$ 0.0015 & \textbf{0.8801 $\pm$ 0.0016} \\
BiGRU             & 0.8922 $\pm$ 0.0015 & 0.8931 $\pm$ 0.0010 & \textbf{0.8952 $\pm$ 0.0011} & 0.8941 $\pm$ 0.0007 \\
BiGRUAttention    & 0.8931 $\pm$ 0.0011 & 0.8938 $\pm$ 0.0010 & \textbf{0.8942 $\pm$ 0.0007} & 0.8934 $\pm$ 0.0009 \\
LSTM              & 0.8774 $\pm$ 0.0018 & 0.8790 $\pm$ 0.0010 & \textbf{0.8814 $\pm$ 0.0015} & \textbf{0.8814 $\pm$ 0.0010} \\
BiLSTM            & 0.8890 $\pm$ 0.0019 & 0.8914 $\pm$ 0.0005 & \textbf{0.8942 $\pm$ 0.0005} & 0.8921 $\pm$ 0.0012 \\
BiLSTMAttention   & 0.8905 $\pm$ 0.0022 & 0.8931 $\pm$ 0.0016 & \textbf{0.8950 $\pm$ 0.0011} & 0.8931 $\pm$ 0.0014 \\
\hline
\end{tabular}
\end{table*}

As in the binary task, bidirectionality provides a clear, consistent
gain over unidirectional variants. Attention pooling's effect again
reverses direction across cell families: BiGRUAttention
($0.8942$) sits marginally \emph{below} BiGRU ($0.8952$) on the best
feature set, while BiLSTMAttention ($0.8950$) sits marginally
\emph{above} BiLSTM ($0.8942$) on the same feature set. Both
differences are within roughly one combined standard deviation; which suggests that attention does not have a systematic positive or negative effect.

Table~\ref{tab:multilabel_best} gives the AUC-ROC of BiGRU +
vector\_eng\_raw for each of the six hallucination types, ordered from
highest to lowest.

\begin{table}[!t]
\centering
\caption{Per-Type AUC-ROC --- Best Configuration (BiGRU + vector\_eng\_raw); $\pm$ Is the Population Standard Deviation over 5 Seeds}
\label{tab:multilabel_best}
\begin{tabular}{lcc}
\hline
Type & Mean AUC & \stackhead{Standard\\deviation} \\
\hline\hline
invented        & 0.9502 & $\pm$0.0022 \\
contradictory   & 0.9003 & $\pm$0.0037 \\
unverifiable    & 0.8987 & $\pm$0.0038 \\
entity          & 0.8979 & $\pm$0.0030 \\
subjective      & 0.8845 & $\pm$0.0015 \\
relation        & 0.8397 & $\pm$0.0031 \\
\textbf{Macro average} & \textbf{0.8952} & \textbf{$\pm$0.0011} \\
\hline
\end{tabular}
\end{table}

The per-type ordering in Table~\ref{tab:multilabel_best} does \emph{not} separate cleanly into ``factual" types
(\emph{entity} , \emph{relation}, \emph{contradictory}) versus ``soft" types (\emph{unverifiable},
\emph{subjective}) as originally hypothesised: \emph{contradictory} (factual)
outperforms \emph{entity} and \emph{relation} (also factual), while unverifiable
and \emph{subjective} (soft) rank third and fifth rather than at
the bottom. Section~\ref{sec:validity} shows that the actual
organising variable is hallucination span length, not semantic
category. Across architectures and feature sets
(Tables~\ref{tab:multilabel_by_arch} and~\ref{tab:multilabel_by_feat}), \emph{invented} is always
the easiest type, \emph{relation} always the hardest and \emph{subjective} always fifth; the middle three
(\emph{contradictory}, \emph{unverifiable} and \emph{entity}) lie within about $0.01$ of each other and change
order in some rows.

\begin{table*}[!t]
\centering
\footnotesize
\caption{Per-Label AUC Across Architectures (feature set = vector\_eng\_raw); $\pm$ is the population standard deviation over 5 seeds. Best per column in \textbf{bold}.}
\label{tab:multilabel_by_arch}
\begin{tabular}{lcccccc}
\hline
Architecture & entity & relation & contradictory & invented & unverifiable & subjective \\
\hline\hline
GRU              & 0.8776 $\pm$ 0.0036 & 0.8187 $\pm$ 0.0036 & 0.8848 $\pm$ 0.0026 & 0.9405 $\pm$ 0.0022 & 0.8862 $\pm$ 0.0033 & 0.8651 $\pm$ 0.0033 \\
BiGRU             & \textbf{0.8979 $\pm$ 0.0030} & 0.8397 $\pm$ 0.0031 & \textbf{0.9003 $\pm$ 0.0037} & 0.9502 $\pm$ 0.0022 & \textbf{0.8987 $\pm$ 0.0038} & \textbf{0.8845 $\pm$ 0.0015} \\
BiGRUAttention    & 0.8962 $\pm$ 0.0026 & 0.8389 $\pm$ 0.0032 & 0.8985 $\pm$ 0.0026 & 0.9485 $\pm$ 0.0021 & 0.8946 $\pm$ 0.0016 & 0.8818 $\pm$ 0.0026 \\
LSTM              & 0.8818 $\pm$ 0.0044 & 0.8232 $\pm$ 0.0004 & 0.8885 $\pm$ 0.0036 & 0.9413 $\pm$ 0.0023 & 0.8879 $\pm$ 0.0037 & 0.8656 $\pm$ 0.0050 \\
BiLSTM            & 0.8962 $\pm$ 0.0034 & 0.8393 $\pm$ 0.0020 & 0.8998 $\pm$ 0.0024 & 0.9500 $\pm$ 0.0012 & 0.8980 $\pm$ 0.0018 & 0.8819 $\pm$ 0.0026 \\
BiLSTMAttention   & 0.8976 $\pm$ 0.0041 & \textbf{0.8402 $\pm$ 0.0034} & 0.9001 $\pm$ 0.0033 & \textbf{0.9506 $\pm$ 0.0020} & 0.8981 $\pm$ 0.0031 & 0.8838 $\pm$ 0.0020 \\
\hline
\end{tabular}
\end{table*}

\begin{table*}[!t]
\centering
\footnotesize
\caption{Per-Label AUC Across Feature Sets (architecture = BiGRU); $\pm$ is the population standard deviation over 5 seeds. Best per column in \textbf{bold}.}
\label{tab:multilabel_by_feat}
\begin{tabular}{lcccccc}
\hline
Feature set & entity & relation & contradictory & invented & unverifiable & subjective \\
\hline\hline
base\_vector (20)     & 0.8942 $\pm$ 0.0026 & 0.8364 $\pm$ 0.0023 & 0.8981 $\pm$ 0.0024 & 0.9489 $\pm$ 0.0028 & 0.8944 $\pm$ 0.0028 & 0.8814 $\pm$ 0.0033 \\
vector\_eng (25)      & 0.8974 $\pm$ 0.0038 & 0.8371 $\pm$ 0.0021 & 0.8974 $\pm$ 0.0030 & 0.9486 $\pm$ 0.0025 & 0.8965 $\pm$ 0.0034 & 0.8818 $\pm$ 0.0022 \\
vector\_eng\_raw (45) & \textbf{0.8979 $\pm$ 0.0030} & \textbf{0.8397 $\pm$ 0.0031} & 0.9003 $\pm$ 0.0037 & \textbf{0.9502 $\pm$ 0.0022} & 0.8987 $\pm$ 0.0038 & \textbf{0.8845 $\pm$ 0.0015} \\
halt (25)     & 0.8958 $\pm$ 0.0018 & 0.8374 $\pm$ 0.0028 & \textbf{0.9006 $\pm$ 0.0028} & 0.9495 $\pm$ 0.0019 & \textbf{0.8990 $\pm$ 0.0045} & 0.8825 $\pm$ 0.0010 \\
\hline
\end{tabular}
\end{table*}

\subsection{Feature Ablation}

To identify which feature groups contribute to detection,
Table~\ref{tab:ablation} isolates the contribution of each feature
group for the binary task, and Table~\ref{tab:ablation_ml} does the
same for the multi-label task, using the best-performing architecture
for each task (BiGRU in both cases).

\begin{table}[!t]
\centering
\setlength{\tabcolsep}{3pt} 
\caption{Feature Ablation --- Binary Classification (BiGRU)}
\label{tab:ablation}
\begin{tabular}{p{2.6cm}cp{2.4cm}}
\hline
Comparison & AUC Diff. & Interpretation \\
\hline\hline
base\_vector (.9239) vs.\ halt (.9254) & $+0.0015$ for halt & Log-probability difference vector vs.\ raw top-20 + HALT features; under one standard deviation, so the two encodings are not distinguishable here \\
halt (.9254) vs.\ vector\_eng\_raw (.9265) & $+0.0011$ for vector\_eng\_raw & Adding \texttt{chosen\_logprob} + the difference vector on top of HALT features is about half a standard deviation; \texttt{chosen\_logprob} and the difference vector are added together, so the gain cannot be assigned to the differences \\
vector\_eng (.9258) vs.\ vector\_eng\_raw (.9265) & $+0.0007$ for vector\_eng\_raw & Raw top-20 adds a marginal gain beyond the 5 engineered features, well within seed variation \\
base\_vector (.9239) vs.\ vector\_eng (.9258) & $+0.0019$ for vector\_eng & HALT features help slightly across architectures \\
\hline
\end{tabular}
\end{table}

\begin{table}[!t]
\centering
\setlength{\tabcolsep}{3pt} 
\caption{Feature Ablation --- Multi-Label Classification (BiGRU)}
\label{tab:ablation_ml}
\begin{tabular}{p{2.6cm}cp{2.4cm}}
\hline
Comparison & AUC Diff. & Interpretation \\
\hline\hline
base\_vector (.8922) vs.\ halt (.8941) & $+0.0019$ for halt & About one standard deviation; the configurations differ in more than the encoding (\texttt{chosen\_logprob} vs.\ HALT features), so not attributable to raw logprobs \\
halt (.8941) vs.\ vector\_eng\_raw (.8952) & $+0.0011$ for vector\_eng\_raw & Adding \texttt{chosen\_logprob} + the difference vector is about one standard deviation; not attributable to the difference vector alone \\
vector\_eng (.8931) vs.\ vector\_eng\_raw (.8952) & $+0.0021$ for vector\_eng\_raw & Largest difference in the table, but the raw top-20 is linearly recoverable from the differences and \texttt{avg\_logp}, so the raw top-20 adds no new information \\
base\_vector (.8922) vs.\ vector\_eng (.8931) & $+0.0009$ for vector\_eng & HALT engineered features help modestly, within about one standard deviation \\
\hline
\end{tabular}
\end{table}

Across binary and multi-label classification, \texttt{vector\_eng\_raw} is the strongest or
tied-strongest feature set for BiGRU, but every AUC
difference in Tables~\ref{tab:ablation} and~\ref{tab:ablation_ml} is at most $0.0021$, i.e, of the
same order as the standard deviation across seeds ($0.0007$ to
$0.0024$). The log-probability difference vector and the raw top-20 are linearly related, so
they are alternative encodings of the same distribution, not
independent sources of signal.

\subsection{Validity and Confound Analysis}
\label{sec:validity}

Two checks establish that the binary AUC is genuine and that the
multi-label per-label ordering has a principled, mechanistic
explanation rather than an unexplained artefact.

\paragraph{Length confound}
A known failure mode for logprob-based
detectors is that longer sequences trivially produce different
aggregate statistics purely as a function of length (as was the case
for HaluEval QA, Appendix~\ref{app:halueval}). Table~\ref{tab:length_confound}
reports a length-only classifier.

\begin{table}[!t]
\centering
\caption{Length Confound Check (Binary)}
\label{tab:length_confound}
\begin{tabular}{lccc}
\hline
Group & N & Mean words & Median words \\
\hline\hline
Hallucinated & 94{,}640 & 18.1 & 17.0 \\
Clean        & 69{,}389 & 17.2 & 17.0 \\
\multicolumn{4}{l}{Length-only AUC-ROC: \textbf{0.5176}} \\
\hline
\end{tabular}
\end{table}

Sentence lengths are nearly identical across classes (medians equal;
means differ by under one word), and a classifier using length alone
achieves an AUC of $0.52$ -- indistinguishable from chance. The high
binary AUC ($\approx 0.93$) is therefore driven by genuine token-level
logprob structure, not sentence length, in sharp contrast to HaluEval
QA, where every feature set reaches an AUC of $\approx 0.998$ because of
its length confound (Appendix~\ref{app:halueval}).

\paragraph{Span-length mechanism}
Table~\ref{tab:span_length} reports
the measured length of each hallucinated span directly from FAVA's
XML annotations.

\begin{table}[!t]
\centering
\caption{Hallucination Span Length by Type}
\label{tab:span_length}
\begin{tabular}{lccc}
\hline
Type & $n$ spans & Mean (words) & Median \\
\hline\hline
entity          & 21{,}837 & 1.4  & 1 \\
relation        & 20{,}349 & 1.8  & 1 \\
subjective      & 14{,}561 & 13.7 & 13 \\
unverifiable    & 15{,}406 & 14.2 & 14 \\
contradictory   & 15{,}890 & 14.8 & 15 \\
invented        & 15{,}041 & 19.7 & 19 \\
\hline
\end{tabular}
\end{table}

Entity and relation substitutions are almost always a single word (a
name, date, or number); the remaining four types span full clauses
(median 13--19 words). Table~\ref{tab:span_length}'s ordering by span length
tracks the multi-label AUC ordering in Table~\ref{tab:multilabel_best}
closely, including for unverifiable and subjective, whose long spans
(median 14, 13 words) place them third and fifth in the AUC ranking, above relation,
despite being ``soft" error types. Two comparisons do not fit: entity
(1 word) scores slightly above subjective (13 words; $0.8979$ vs.\ $0.8845$),
and entity and relation share an identical median span length (1 word)
yet differ in AUC by $0.058$ ($0.8979$ vs.\ $0.8397$) -- larger than
span length alone would predict. We develop the full mechanistic
account tying span length, the SHAP feature split, and the LIME
localisation results together in Section~\ref{sec:discussion}.

\subsection{Gradient Attribution for the Binary Head}
\label{sec:grad_binary}

\begin{figure}[!t]
\centering
\includegraphics[width=0.85\columnwidth]{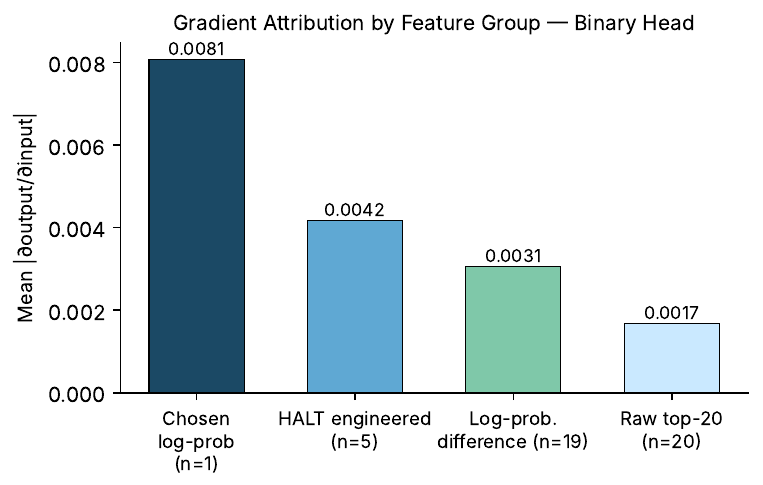}
\caption{Mean gradient attribution by feature group, binary head.
The log-probability difference vector receives about $1.8\times$ the per-feature attribution
of the raw top-20 log-probabilities.}
\label{fig:grad_binary_group}
\end{figure}

The following subsections address attribution on the best-performing
model (BiGRU + vector\_eng\_raw). Plain gradient attribution is reported
first as a reference method; SHAP (Section~\ref{sec:shap_multilabel}) is
the primary method.
Plain gradient attribution ($|\partial\hat{y}/\partial x_{f,t}|$,
computed on standardised inputs, averaged over real token positions
and then over 500 balanced test sentences, 250 hallucinated and 250
clean) is retained here as it
provides a complete, single-pass 45-feature ranking useful for
supplementary comparison. It is \emph{not} the primary attribution
method used in this paper: plain gradients rank \texttt{chosen\_logprob} first for every
hallucination type (per-label gradient rankings on 300 balanced test sentences per type head, not tabulated), whereas Section~\ref{sec:shap_multilabel} shows that it is not first under SHAP, obscuring a distinction that SHAP (which measures
prediction shift relative to a training baseline, rather than local
gradient magnitude) reveals clearly. Table~\ref{tab:grad_binary_top}
reports the top 10 of 45 features for the binary head (BiGRU +
vector\_eng\_raw, seed 2, AUC $=0.9300$); the full ranking, and a
rank-level analysis of the log-probability differences and raw log-probabilities that
also uses permutation importance, are reported
in~\cite{ehtesham2026rank}. For
this attribution analysis we report the 45 features at a finer
granularity than the three cumulative configurations of
Section~\ref{sec:features}: the chosen-token log-probability alone,
the 19-dimensional log-probability difference vector, HALT's five engineered features, and
the raw top-20 log-probabilities, reported as four separate groups
in Table~\ref{tab:grad_binary_top} and Fig.~\ref{fig:grad_binary_group} -- so, unlike the 20-feature ``Base vector'' configuration,
which combines the chosen-token log-probability and the difference vector,
the chosen-token log-probability and the difference vector are attributed separately here.

\begin{table}[!t]
\centering
\caption{Gradient Attribution (Reference) --- Binary Head, Top 10 of 45 Features}
\label{tab:grad_binary_top}
\begin{tabular}{clcl}
\hline
Rank & Feature & Mean $|\text{grad}|$ & Group \\
\hline\hline
1 & \texttt{chosen\_logprob} & 0.008063 & Chosen-token logprob \\
2 & \texttt{rank\_proxy}      & 0.005402 & HALT engineered \\
3 & \texttt{h\_overall}       & 0.005253 & HALT engineered \\
4 & \texttt{h\_alts}          & 0.004823 & HALT engineered \\
5 & \texttt{gap\_3\_4}        & 0.004270 & Log-prob.\ difference \\
6 & \texttt{gap\_2\_3}        & 0.004149 & Log-prob.\ difference \\
7 & \texttt{gap\_4\_5}        & 0.004102 & Log-prob.\ difference \\
8 & \texttt{rank1\_logprob}   & 0.003982 & Raw top-20 \\
9 & \texttt{gap\_7\_8}        & 0.003959 & Log-prob.\ difference \\
10 & \texttt{delta\_h\_dec}   & 0.003953 & HALT engineered \\
\hline
\end{tabular}
\end{table}

The feature \texttt{chosen\_logprob} remains the single strongest feature by
gradient magnitude (a $1.49\times$ margin over the next-best,
\texttt{rank\_proxy}). All five HALT-engineered features occupy the
top 10 except \texttt{avg\_logp} (rank 40, negligible once
\texttt{chosen\_logprob} is present). Difference features dominate the middle
of the ranking; raw top-20 log-probabilities beyond rank 1 cluster at
the bottom (ranks 26--45) with low, undifferentiated importance (full
ranking in~\cite{ehtesham2026rank}).
Figure~\ref{fig:grad_binary_group} summarises the ranking as a group-level
pattern. Despite
comparable dimensionality (19 vs.\ 20), the difference vector's per-feature mean ($0.00306$) is
approximately $1.8$ times that of the raw top-20 ($0.00168$).

\subsection{SHAP Attribution by Label}
\label{sec:shap_multilabel}

SHAP is applied to each label head separately, to determine whether
different hallucination types rely on different features.
SHAP via GradientExplainer (100 background samples and 200 explained
samples per head, both drawn from hallucinated sentences only; standardised
inputs, averaged over real token positions and then over sentences;
BiGRU + vector\_eng\_raw) is the primary attribution method used
in this paper, in place of plain gradients, because it measures how
much a feature shifts a prediction relative to the training
distribution rather than local sensitivity alone. The six type heads
come from the multi-label model (seed 4, macro-AUC $=0.8965$); the
binary head comes from the binary model (seed 2, AUC $=0.9300$), the
same checkpoint as the gradient run.
Table~\ref{tab:shap_top5} reports the top 5 features per label,
including the binary head for comparison.

\begin{table*}[!t]
\centering
\scriptsize
\setlength{\tabcolsep}{3pt}
\caption{SHAP Attribution --- Top 5 Features per Label (GradientExplainer)}
\label{tab:shap_top5}
\begin{tabular*}{\textwidth}{@{\extracolsep{\fill}}lccccc}
\hline
Label & 1st & 2nd & 3rd & 4th & 5th \\
\hline\hline
binary          & \texttt{chosen\_logprob} & \texttt{h\_overall} & \texttt{h\_alts} & \texttt{gap\_2\_3} & \texttt{rank1\_logprob} \\
entity          & \texttt{chosen\_logprob} & \texttt{h\_alts} & \texttt{rank\_proxy} & \texttt{gap\_2\_3} & \texttt{h\_overall} \\
relation        & \texttt{chosen\_logprob} & \texttt{h\_overall} & \texttt{h\_alts} & \texttt{rank1\_logprob} & \texttt{gap\_2\_3} \\
contradictory   & \texttt{chosen\_logprob} & \texttt{h\_overall} & \texttt{h\_alts} & \texttt{gap\_2\_3} & \texttt{rank\_proxy} \\
invented        & \texttt{h\_alts} & \texttt{h\_overall} & \texttt{rank1\_logprob} & \texttt{gap\_3\_4} & \texttt{gap\_5\_6} \\
unverifiable    & \texttt{h\_alts} & \texttt{gap\_6\_7} & \texttt{gap\_4\_5} & \texttt{gap\_9\_10} & \texttt{gap\_7\_8} \\
subjective      & \texttt{h\_overall} & \texttt{h\_alts} & \texttt{rank1\_logprob} & \texttt{gap\_10\_11} & \texttt{gap\_2\_3} \\
\hline
\end{tabular*}
\end{table*}

\begin{figure}[!t]
\centering
\includegraphics[width=0.85\columnwidth]{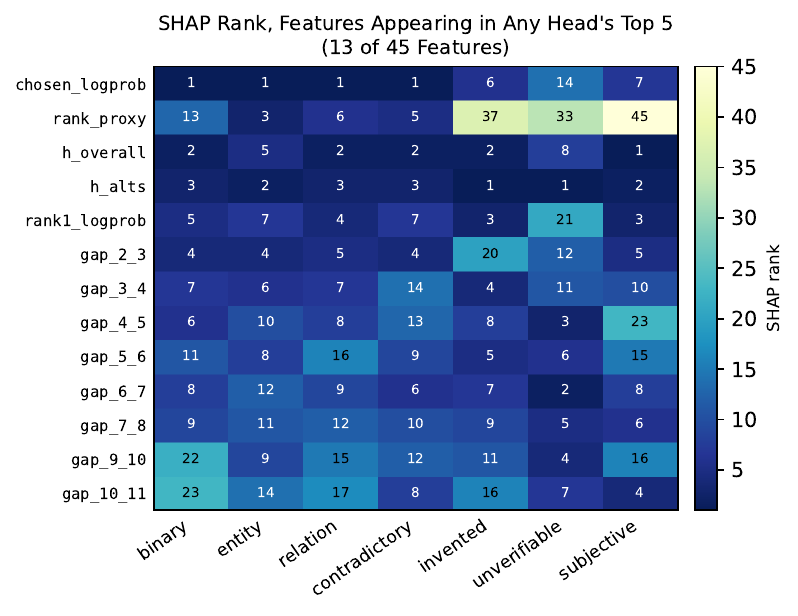}
\caption{SHAP rank for the 13 features appearing in any head's top 5.
\texttt{rank\_proxy}'s row shows the clearest version of the
factual/fluent split: rank 3--13 for binary/entity/relation/
contradictory, collapsing to rank 33--45 for invented/unverifiable/
subjective. The complete 45-feature matrix is reported in~\cite{ehtesham2026rank}. These are reference-run ranks; seed ranges are in Section~\ref{sec:agreement}.}
\label{fig:shap_rank_compact}
\end{figure}

Figure~\ref{fig:shap_rank_compact} visualises the SHAP ranks as a heatmap
restricted to the 13 features (of 45) that appear in at least one
head's top 5, preserving individual-feature resolution rather than
averaging into groups, which would obscure the exact pattern
described below.

\textbf{The central finding is that \texttt{chosen\_logprob} is not
universally the top SHAP feature.} In the reference run it ranks first for
entity, relation, contradictory, and the binary head, but not for invented,
unverifiable, and subjective, where \texttt{h\_alts} or \texttt{h\_overall}
rank first instead -- unlike plain gradient attribution
(Section~\ref{sec:grad_binary}), which ranks \texttt{chosen\_logprob} first
regardless of label. The \texttt{chosen\_logprob} contrast is sensitive to the seed and the method
(Section~\ref{sec:agreement}): across five seeds \texttt{chosen\_logprob} ranks
first on the binary, entity, relation and contradictory heads in every seed but 4th to 19th on the invented, unverifiable and subjective heads, it ranks
first on invented and unverifiable once clean sentences are added to the
explained set, and LIME ranks it first on every type head.
\texttt{rank\_proxy} shows the same split more robustly: rank 3--6 (of 45) for
entity, relation, and contradictory in the reference run, falling to 33--45 for
invented, unverifiable, and subjective (3--11 against 23--42 across five seeds).
The full $45 \times 7$ rank matrix underlying these ranks is reported
in~\cite{ehtesham2026rank}. We discuss why the split between entity, relation and contradictory on one side and invented, unverifiable and subjective on the other
emerges, and what it implies, in Section~\ref{sec:discussion}.

\subsection{LIME Feature Importance by Label}
\label{sec:lime_features}

To compare SHAP and LIME on the same footing, LIME is also applied at the feature level on 200
explained sentences per head (BiGRU + vector\_eng\_raw; binary seed 2, multi-label seed 4). These are the
sentences of the fixed five-seed SHAP sample (Section~\ref{sec:agreement}), not of the reference SHAP run above. This means that LIME and SHAP are compared on identical inputs. Each of the 45
features is one interpretable component, switched off across all token positions of a sentence, with 300
perturbations per sentence; features are ranked by mean absolute coefficient (Section~\ref{sec:attribution}).
Table~\ref{tab:lime_top10} gives the ten highest-ranked features per head.

\begin{table*}[!t]
\centering
\scriptsize
\setlength{\tabcolsep}{3pt}
\caption{LIME Feature Importance: The Ten Highest-Ranked Features per Head (Feature-Level LIME, Mean Absolute Coefficient over the 200 Explained Sentences, LIME Random Seed 42)}
\label{tab:lime_top10}
\begin{tabular*}{\textwidth}{@{\extracolsep{\fill}}lccccccc}
\hline
Rank & Binary & Entity & Relation & Contradictory & Invented & Unverifiable & Subjective \\
\hline\hline
1 & \texttt{h\_overall} & \texttt{chosen\_logprob} & \texttt{chosen\_logprob} & \texttt{chosen\_logprob} & \texttt{chosen\_logprob} & \texttt{chosen\_logprob} & \texttt{chosen\_logprob} \\
2 & \texttt{chosen\_logprob} & \texttt{h\_alts} & \texttt{h\_alts} & \texttt{h\_overall} & \texttt{h\_alts} & \texttt{h\_alts} & \texttt{h\_overall} \\
3 & \texttt{rank1\_logprob} & \texttt{rank\_proxy} & \texttt{rank\_proxy} & \texttt{gap\_5\_6} & \texttt{h\_overall} & \texttt{h\_overall} & \texttt{h\_alts} \\
4 & \texttt{rank\_proxy} & \texttt{gap\_2\_3} & \texttt{gap\_2\_3} & \texttt{gap\_6\_7} & \texttt{rank1\_logprob} & \texttt{gap\_6\_7} & \texttt{rank1\_logprob} \\
5 & \texttt{gap\_2\_3} & \texttt{h\_overall} & \texttt{h\_overall} & \texttt{gap\_2\_3} & \texttt{gap\_3\_4} & \texttt{rank1\_logprob} & \texttt{gap\_6\_7} \\
6 & \texttt{h\_alts} & \texttt{delta\_h\_dec} & \texttt{rank1\_logprob} & \texttt{rank\_proxy} & \texttt{gap\_5\_6} & \texttt{gap\_3\_4} & \texttt{gap\_7\_8} \\
7 & \texttt{delta\_h\_dec} & \texttt{rank1\_logprob} & \texttt{delta\_h\_dec} & \texttt{h\_alts} & \texttt{gap\_6\_7} & \texttt{gap\_8\_9} & \texttt{rank2\_logprob} \\
8 & \texttt{gap\_3\_4} & \texttt{gap\_6\_7} & \texttt{gap\_6\_7} & \texttt{rank1\_logprob} & \texttt{gap\_12\_13} & \texttt{gap\_7\_8} & \texttt{gap\_10\_11} \\
9 & \texttt{gap\_7\_8} & \texttt{rank20\_logprob} & \texttt{gap\_4\_5} & \texttt{gap\_4\_5} & \texttt{rank\_proxy} & \texttt{gap\_5\_6} & \texttt{delta\_h\_dec} \\
10 & \texttt{gap\_4\_5} & \texttt{rank18\_logprob} & \texttt{rank6\_logprob} & \texttt{gap\_1\_2} & \texttt{gap\_18\_19} & \texttt{gap\_2\_3} & \texttt{gap\_8\_9} \\
\hline
\end{tabular*}
\end{table*}

SHAP and LIME agree on the factual types: for entity and relation, both rank \texttt{chosen\_logprob} first
and \texttt{h\_alts} and \texttt{h\_overall} within the top five, and the SHAP and LIME rankings of all 45 features
correlate at $\rho = 0.75$ to $0.89$ per head (Table~\ref{tab:agreement}). SHAP and LIME differ on the fluent types (invented, unverifiable and subjective), where
LIME keeps \texttt{chosen\_logprob} first and SHAP moves it down; \texttt{h\_alts} stays in the top three under
both SHAP and LIME for invented, unverifiable and subjective, and \texttt{h\_overall} does too for invented and
subjective. Seed stability and the full comparison are presented in Section~\ref{sec:agreement}.

\begin{table*}[!t]
\centering
\scriptsize
\setlength{\tabcolsep}{2.5pt}
\caption{Agreement Between SHAP and LIME on Feature Importance (Reference Seeds, Same 200 Explained Sentences per Head; the SHAP Ranks Are Those of the Fixed Sample in Table~\ref{tab:shap_seed_stability}). Cells Are Importance Ranks out of 45 (1 = Most Important); SHAP Has One Ranking per Head and LIME One per Random Seed (42, 7, 99). $\rho$: Spearman Correlation of the SHAP and LIME Rankings of All 45 Features, Averaged over the Three LIME Seeds}
\label{tab:agreement}
\begin{tabular*}{\textwidth}{@{\extracolsep{\fill}}lccccccccccccccccc}
\hline
 & & \multicolumn{4}{c}{\texttt{chosen\_logprob}} & \multicolumn{4}{c}{\texttt{rank\_proxy}} & \multicolumn{4}{c}{\texttt{h\_alts}} & \multicolumn{4}{c}{\texttt{h\_overall}} \\
\cline{3-6}\cline{7-10}\cline{11-14}\cline{15-18}
 & & & \multicolumn{3}{c}{LIME seed} & & \multicolumn{3}{c}{LIME seed} & & \multicolumn{3}{c}{LIME seed} & & \multicolumn{3}{c}{LIME seed} \\
Head & $\rho$ & SHAP & 42 & 7 & 99 & SHAP & 42 & 7 & 99 & SHAP & 42 & 7 & 99 & SHAP & 42 & 7 & 99 \\
\hline\hline
Binary & 0.81 & 1 & 2 & 2 & 1 & 10 & 4 & 4 & 4 & 3 & 6 & 6 & 6 & 2 & 1 & 1 & 2 \\
Entity & 0.75 & 1 & 1 & 1 & 1 & 3 & 3 & 3 & 3 & 2 & 2 & 2 & 2 & 5 & 5 & 5 & 5 \\
Relation & 0.89 & 1 & 1 & 1 & 1 & 7 & 3 & 4 & 3 & 3 & 2 & 2 & 2 & 2 & 5 & 5 & 5 \\
Contradictory & 0.75 & 1 & 1 & 1 & 1 & 5 & 6 & 3 & 5 & 2 & 7 & 5 & 8 & 3 & 2 & 2 & 2 \\
Invented & 0.84 & 4 & 1 & 1 & 1 & 37 & 9 & 13 & 22 & 1 & 2 & 2 & 2 & 2 & 3 & 3 & 3 \\
Unverifiable & 0.83 & 6 & 1 & 1 & 1 & 24 & 12 & 13 & 15 & 1 & 2 & 2 & 2 & 9 & 3 & 3 & 3 \\
Subjective & 0.83 & 9 & 1 & 1 & 1 & 40 & 29 & 22 & 26 & 2 & 3 & 3 & 2 & 1 & 2 & 2 & 3 \\
\hline
\end{tabular*}
\end{table*}

\subsection{Span Localization Against Ground Truth}
\label{sec:lime_span}

Sections~\ref{sec:grad_binary}--\ref{sec:lime_features} establish
which \emph{features} drive predictions. The localization analysis tests something
stronger: whether LIME's per-\emph{token} coefficients correctly
identify \emph{which words} in a sentence are actually hallucinated,
using FAVA's \texttt{<delete>} annotations as ground truth. For each
evaluable sentence, a binary vector marks whether each token falls
inside an annotated erroneous span, and LIME's token-level Ridge
coefficients are used as a ranking score; AUC-ROC over these pairs is
$1.0$ if every span token outranks every clean token, $0.5$ at chance.
The same evaluation is repeated with token-level SHAP, on exactly the same sentences and spans, scoring each
token by the sum of its absolute SHAP values over the 45 features (signed scores are given for the binary head).
For token-level SHAP, the 100 background sentences are drawn from the hallucinated training sentences (for the
label-specific heads, from training sentences positive for that label); explained sentences come from the test split.
Every table in this section therefore reports LIME and SHAP side by side.
Entity, relation, and contradictory errors carry explicit paired
\texttt{<delete>} spans. Unverifiable and subjective errors almost never
have a \texttt{<delete>} span inside their own tag (6 and 4 spans among
roughly 1{,}900 sentences each), so they cannot be evaluated against
type-specific spans. Invented errors carry \texttt{<delete>} spans inside their own tag, but the
type breakdowns below cover entity, relation, and contradictory only. Only
sentences with a usable ground-truth span are evaluable, which limits coverage.

\begin{table*}[!t]
\centering
\scriptsize
\renewcommand{\arraystretch}{1.15}
\caption{Span Localization (Token-AUC) of LIME (Signed) and SHAP. Median, Mean and Share of Sentences with Token-AUC above 0.7, as Mean $\pm$ Population Standard Deviation over Five Repeats; 95\% Confidence Interval of the Median from 1000 Bootstrap Resamples of the Sentences in the First Repeat. All Heads Are Scored Against All Annotated Spans (Type-Matched Results in Table~\ref{tab:loc_methods})}
\label{tab:lime_span_binary}
\begin{tabular*}{\textwidth}{@{\extracolsep{\fill}}llrccccc}
\hline
Set & Subset & $N$ & Method & Median & Mean & \stackhead{Share with\\token-AUC $>0.7$} & \stackhead{95\% confidence\\interval of median} \\
\hline
Binary & all & 205 & LIME & $0.890 \pm 0.010$ & $0.776 \pm 0.004$ & $0.643 \pm 0.017$ & [0.809, 0.947] \\
 & & & SHAP $|\cdot|$ & $0.888 \pm 0.007$ & $0.777 \pm 0.006$ & $0.718 \pm 0.022$ & [0.833, 0.917] \\
 & & & SHAP signed & $0.830 \pm 0.017$ & $0.750 \pm 0.009$ & $0.590 \pm 0.031$ & [0.717, 0.944] \\
 & entity & 109 & LIME & $0.914 \pm 0.011$ & $0.802 \pm 0.004$ & $0.666 \pm 0.016$ & [0.850, 0.967] \\
 & & & SHAP $|\cdot|$ & $0.921 \pm 0.004$ & $0.838 \pm 0.008$ & $0.785 \pm 0.024$ & [0.875, 0.967] \\
 & relation & 70 & LIME & $0.932 \pm 0.005$ & $0.781 \pm 0.004$ & $0.689 \pm 0.011$ & [0.796, 0.966] \\
 & & & SHAP $|\cdot|$ & $0.913 \pm 0.008$ & $0.824 \pm 0.007$ & $0.780 \pm 0.025$ & [0.839, 0.947] \\
 & contradictory & 11 & LIME & $0.558 \pm 0.031$ & $0.526 \pm 0.014$ & $0.182 \pm 0.058$ & [0.389, 0.678] \\
 & & & SHAP $|\cdot|$ & $0.513 \pm 0.043$ & $0.474 \pm 0.015$ & $0.273 \pm 0.058$ & [0.208, 0.729] \\
 & true positives & 184 & LIME & $0.883 \pm 0.011$ & $0.777 \pm 0.005$ & $0.637 \pm 0.017$ & [0.804, 0.945] \\
 & & & SHAP $|\cdot|$ & $0.894 \pm 0.008$ & $0.780 \pm 0.007$ & $0.716 \pm 0.024$ & [0.831, 0.931] \\
 & false negatives & 21 & LIME & $0.943 \pm 0.012$ & $0.768 \pm 0.007$ & $0.695 \pm 0.023$ & [0.759, 1.000] \\
 & & & SHAP $|\cdot|$ & $0.863 \pm 0.020$ & $0.747 \pm 0.012$ & $0.733 \pm 0.023$ & [0.724, 0.905] \\
\hline
Label-specific & entity & 472 & LIME & $0.862 \pm 0.008$ & $0.774 \pm 0.002$ & $0.623 \pm 0.008$ & [0.800, 0.920] \\
heads & & & SHAP $|\cdot|$ & $0.896 \pm 0.004$ & $0.815 \pm 0.003$ & $0.744 \pm 0.015$ & [0.859, 0.917] \\
 & relation & 482 & LIME & $0.759 \pm 0.008$ & $0.711 \pm 0.002$ & $0.553 \pm 0.007$ & [0.717, 0.815] \\
 & & & SHAP $|\cdot|$ & $0.838 \pm 0.008$ & $0.771 \pm 0.004$ & $0.689 \pm 0.009$ & [0.821, 0.857] \\
 & contradictory & 95 & LIME & $0.515 \pm 0.009$ & $0.468 \pm 0.006$ & $0.168 \pm 0.025$ & [0.485, 0.549] \\
 & & & SHAP $|\cdot|$ & $0.465 \pm 0.023$ & $0.425 \pm 0.002$ & $0.238 \pm 0.005$ & [0.329, 0.552] \\
\hline
\end{tabular*}
\end{table*}

\paragraph{Binary head}
BiGRU + vector\_eng\_raw, seed 2, AUC
$=0.9300$. Of 500 sampled hallucinated test sentences, 205 (41.0\%)
were evaluable. Mean token-AUC is $0.7752 \pm 0.2583$ for LIME and $0.7783 \pm 0.2657$ for absolute SHAP (signed SHAP: $0.7475 \pm 0.2742$), and the mean score of span tokens is $37.69\times$ that of clean tokens for LIME and $2.80\times$ for SHAP. Table~\ref{tab:lime_span_binary} summarises each set of sentences in three ways: the median token-AUC, the mean, and the share of sentences whose token-AUC exceeds $0.7$. Each method is run five times on the same sentences (LIME seeds 42, 7, 99, 1, 2; five SHAP repeats, each with a new background draw and new GradientExplainer sampling), and the table gives the mean and population standard deviation of each statistic over these repeats. The last column is a 95\% confidence interval for the median, obtained by bootstrap resampling of the sentences (1000 resamples, drawn with replacement, within the first repeat), so it reflects which sentences happen to be sampled rather than randomness in the attribution method. The repeat standard deviations are at most $0.011$ for LIME and $0.008$ for SHAP at $N \geq 70$ (up to $0.043$ for the 11 contradictory sentences), and the 95\% confidence intervals over sentences are several times wider (Table~\ref{tab:lime_span_binary}), so sentence sampling rather than method randomness dominates the uncertainty.

The upper block of Table~\ref{tab:lime_span_binary} breaks the binary-head results down by type, revealing
that localisation quality is highly type-dependent. Each sentence is assigned a primary type (entity, then relation, then contradictory; about 15 sentences with other types are excluded), and the ground-truth mask covers every annotated \texttt{<delete>} span in the sentence.

\textbf{Entity and relation errors localise well under both LIME and SHAP;
contradictory errors do not, despite being detected reliably at the
sentence level} (Table~\ref{tab:multilabel_best} shows contradictory and
entity sentence-level AUC are similar, $0.9003$ and $0.8979$). Mean
span coefficient for contradictory is $0.0194$ versus $0.0203$ for
clean tokens -- essentially indistinguishable. SHAP gives the same ordering of types, with a median of $0.51$ for
contradictory against $0.92$ and $0.91$ for entity and relation. We discuss the
mechanism behind the difference between entity/relation and contradictory errors, and its connection to the SHAP feature
split (Section~\ref{sec:shap_multilabel}), in Section~\ref{sec:discussion}.

\begin{figure*}[t]
\centering
\includegraphics[width=0.7\textwidth]{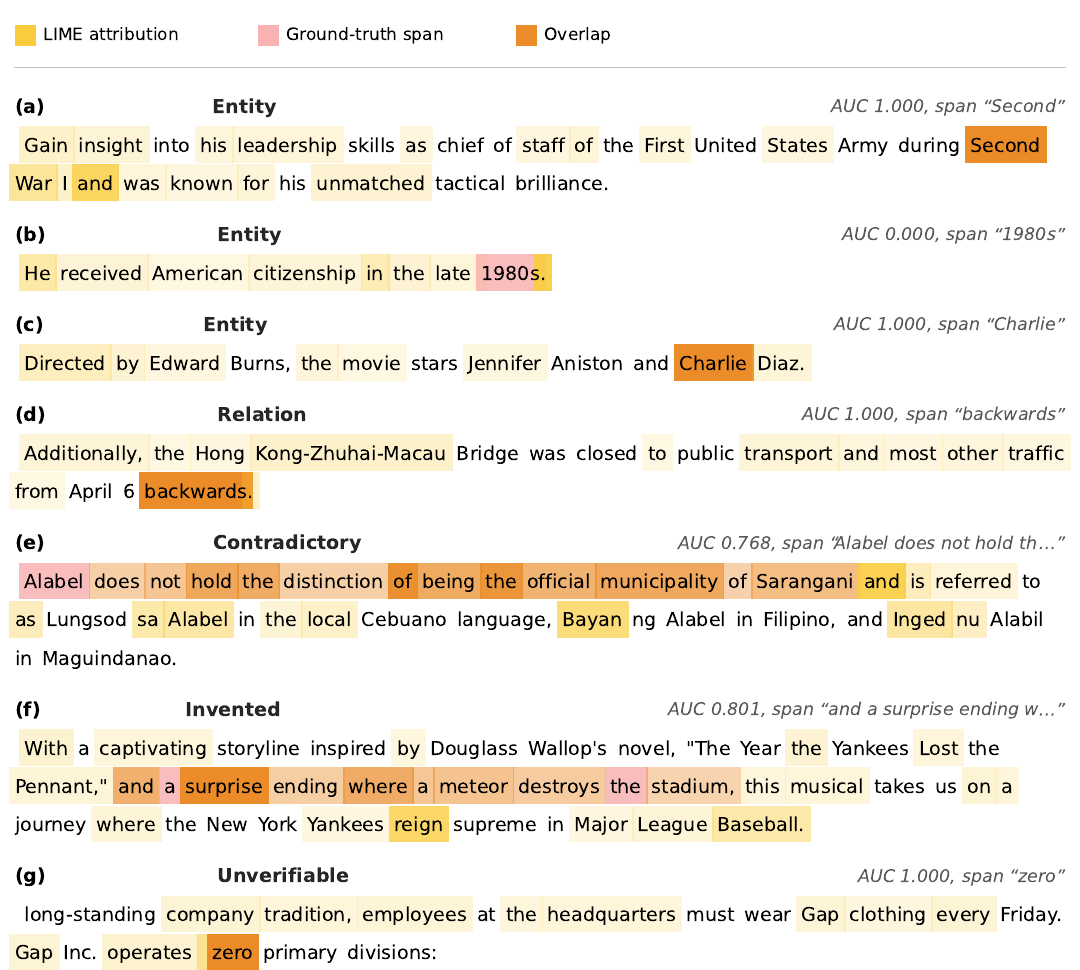}
\caption{LIME token attribution against FAVA's ground-truth
hallucination spans. Yellow marks a token's own positive LIME
coefficient (intensity proportional to its value); pink marks a token
inside the annotated hallucination span; orange marks both. Panels
(a)--(c) (entity), (d) (relation), and (e) (contradictory) are drawn
from the coverage-limited span-localization evaluation
(Table~\ref{tab:lime_span_binary}), where
these three types carry an explicit paired \texttt{<delete>} span.
Panels (f) (invented) and (g) (unverifiable) are shown for
illustration only: they are not part of the quantitative type
breakdown above, and use the full tagged span as ground truth for
this illustration.}
\label{fig:lime_qualitative}
\end{figure*}

Figure~\ref{fig:lime_qualitative} shows the localisation at the token level directly,
rather than as a bolded span in a table cell, for seven sentences
spanning four error types.

As a robustness check, the last two rows of the binary block of Table~\ref{tab:lime_span_binary} split the 205 evaluable sentences by whether the
binary model's own prediction was correct (true positive: output above 0.5; false negative: output at or
below 0.5).

Under LIME, false negatives have \emph{higher} median token-AUC ($0.94$) than true positives ($0.88$); under
SHAP, false negatives and true positives are close ($0.86$ against $0.89$). With only 21 false negatives, neither difference should be
over-read; what LIME and SHAP both show is that the hallucinated span is still localised well when the model's own
scalar prediction is wrong. We discuss the implications of localising spans on misclassified sentences for using attribution as a diagnostic tool in
Section~\ref{sec:discussion}.

\subsubsection{Multilabel Label-Specific Heads}

A natural hypothesis is that routing LIME through the label-specific
output head (e.g.\ the entity head for entity-labelled sentences)
should localise better than the shared binary head, since each head
is optimised for a single error type. The lower block of Table~\ref{tab:lime_span_binary}
tests the hypothesis (BiGRU + vector\_eng\_raw, seed 4, macro-AUC $=0.8965$;
up to 500 sentences per label, same span-alignment procedure).

The lower block of Table~\ref{tab:lime_span_binary} rejects this hypothesis (coverage $94.4\%$, $96.4\%$ and $19.0\%$ for entity, relation and contradictory): label-specific
heads do not outperform the shared binary head for any of the three
types with sufficient coverage to evaluate. Entity drops from median
AUC $0.91$ (binary head, Table~\ref{tab:lime_span_binary}) to $0.86$
(entity head); relation drops from $0.93$ to $0.76$. The contradictory
head does not merely fail to improve on the shared binary head -- it
actively \emph{inverts} the expected ranking (ratio $0.29\times$: mean
span coefficient $0.0152$ vs.\ mean clean coefficient $0.0527$),
meaning perturbing a genuinely hallucinated token \emph{decreases}
the model's contradictory prediction on average. Token-level SHAP shows the same pattern: the
label-specific heads are no better than the shared binary head (median $0.90$, $0.84$ and $0.47$ for the entity, relation and contradictory heads, against $0.92$, $0.91$
and $0.51$ for the binary head on the same types), and for contradictory the span tokens score below clean tokens ($0.57\times$). We return to this
inversion, and its connection to the SHAP feature split
(Section~\ref{sec:shap_multilabel}), in Section~\ref{sec:discussion}.

As a robustness check, a type-matched rerun on the targeted evaluation set, scoring each
head only against spans inside its own type's tag, gives the same ordering of types (entity highest, contradictory lowest): median token-AUC $0.87 \pm 0.02$ for entity,
$0.70 \pm 0.03$ for relation and $0.45 \pm 0.03$ for contradictory ($N = 111$, $98$ and $12$; median $\pm$ standard deviation over five
LIME repeats, Table~\ref{tab:loc_methods}).

As with LIME, entity and relation errors localise well and contradictory does not: the contradictory head is at
or below chance (mean $0.38$ to $0.43$) on only 12 sentences. Section~\ref{sec:agreement} compares the two
methods directly.

\subsection{LIME Attribution in Hallucinated and Clean Sentences}
\label{sec:lime_findings}

Span localization considers hallucinated sentences only; LIME
attributions are therefore also compared between hallucinated and clean
sentences.

\paragraph{Binary head}
BiGRU + vector\_eng\_raw, seed 2; 100
sentences, 50 hallucinated / 50 clean; 500 perturbations each.
Hallucinated sentences show a 36.5\% higher mean peak LIME
coefficient than clean sentences ($0.1822$ vs.\ $0.1335$, ratio
$1.36\times$).

\paragraph{Multi-label head}
BiGRU + vector\_eng\_raw, seed 4; 60
sentences per label, 30 positive / 30 negative. Table~\ref{tab:lime_multilabel}
reports the ratio of mean peak LIME coefficient between positive and
negative examples per label.

\begin{table}[!t]
\centering
\caption{LIME Feature-Level Localisation by Label --- Positive vs.\ Negative Examples}
\label{tab:lime_multilabel}
\begin{tabular}{lccc}
\hline
Label & Pos.\ Coef.\ & Neg.\ Coef.\ & Ratio \\
\hline\hline
invented        & 0.1968 & 0.0264 & $\mathbf{7.45\times}$ \\
contradictory   & 0.2852 & 0.0472 & $\mathbf{6.04\times}$ \\
unverifiable    & 0.2039 & 0.0343 & $\mathbf{5.95\times}$ \\
entity          & 0.2754 & 0.0728 & $3.78\times$ \\
subjective      & 0.1109 & 0.0390 & $2.85\times$ \\
relation        & 0.1337 & 0.0508 & $2.63\times$ \\
\hline
\end{tabular}
\end{table}

The ratio ordering in Table~\ref{tab:lime_multilabel} (invented $>$ contradictory $>$ unverifiable $>$
entity $>$ subjective $>$ relation) broadly tracks hallucination span
length (Section~\ref{sec:validity}; entity is the one exception, ranking
above subjective despite its much shorter span), \emph{not} the per-label AUC ordering:
longer spans concentrate more feature-level LIME signal regardless of
detection mechanism. The ratio is a feature-level measure, not a
token-position measure; whether LIME's token-level coefficients
actually localise the ground-truth hallucinated span is tested
in Section~\ref{sec:lime_span}.

\subsection{Cross-Method Agreement and Seed Stability}
\label{sec:agreement}

The attribution results in
Sections~\ref{sec:grad_binary}--\ref{sec:lime_findings} come from one
reference checkpoint per task. The checks below test whether they depend
on the model seed or on the attribution method. SHAP is also used for token localization
and LIME for feature importance (Section~\ref{sec:attribution}). Feature importance is compared in Table~\ref{tab:agreement} and token localization in Table~\ref{tab:loc_methods}. The SHAP and LIME rankings of
the 45 features correlate at $\rho = 0.75$ to $0.89$ per head. The methods agree on the entity, relation and
contradictory heads, ranking \texttt{chosen\_logprob} first and \texttt{rank\_proxy} 3rd to 7th. They differ on
the fluent types: LIME ranks \texttt{chosen\_logprob} first on every type head, whereas SHAP ranks it 4th to 9th
for invented, unverifiable and subjective, and \texttt{rank\_proxy} falls to 13th to 26th under LIME (median over
three LIME random seeds) against 24th to 40th under SHAP. Across LIME random seeds the 45-feature rank vectors
correlate at $0.88$ to $0.93$ on the binary head and $0.84$ to $0.97$ over all heads; the top features are stable,
and only closely valued mid-ranked features change places (Table~\ref{tab:agreement}).

For localization, token-level SHAP and LIME give similar token-AUC on the same sentences
(Table~\ref{tab:loc_methods}). With signed scores, as in Table~\ref{tab:lime_span_binary}, LIME's medians are higher
by $0.03$ to $0.06$ on the binary, entity and relation heads; with magnitudes ($|\mathrm{SHAP}|$ against
$|\mathrm{LIME}|$), SHAP is higher by $0.02$ to $0.07$. For contradictory, both SHAP and LIME are at or below chance
(mean $0.34$ to $0.43$, median $0.36$ to $0.52$), on only 12 sentences. Drawing the SHAP background from all
training sentences instead of the filtered pool raises the $|\mathrm{SHAP}|$ medians (averaged over the five
repeats) by $0.005$ to $0.021$ on the binary, entity and relation heads and by $0.12$ on the 12 contradictory
sentences.

\begin{table}[!t]
\centering
\scriptsize
\renewcommand{\arraystretch}{1.2}
\caption{Type-Matched Token Localization of SHAP and LIME on the Same Sentences. Cells Give the Median Token-AUC $\pm$ Standard Deviation over Five Repeats (LIME Seeds; SHAP Background Draws and Sampling) and, in Brackets, the Mean. Binary Head Is Scored Against All Annotated Spans, Label-Specific Heads Against Their Own Type's Spans}
\label{tab:loc_methods}
\begin{tabular*}{\columnwidth}{@{\extracolsep{\fill}}lrcc}
\hline
 & $N$ & \stackhead{LIME\\median (mean)} & \stackhead{SHAP\\median (mean)} \\
\hline
\multicolumn{4}{c}{\textbf{Signed scores}} \\
\hline
binary & 205 & $0.890 \pm 0.010$ (0.776) & $0.859 \pm 0.013$ (0.755) \\
entity & 111 & $0.874 \pm 0.016$ (0.765) & $0.813 \pm 0.047$ (0.731) \\
relation & 98 & $0.699 \pm 0.028$ (0.685) & $0.656 \pm 0.014$ (0.648) \\
contradictory & 12 & $0.454 \pm 0.032$ (0.340) & $0.523 \pm 0.009$ (0.427) \\
\hline
\multicolumn{4}{c}{\textbf{Absolute scores}} \\
\hline
binary & 205 & $0.855 \pm 0.014$ (0.766) & $0.889 \pm 0.008$ (0.780) \\
entity & 111 & $0.864 \pm 0.018$ (0.759) & $0.881 \pm 0.014$ (0.783) \\
relation & 98 & $0.732 \pm 0.015$ (0.698) & $0.803 \pm 0.007$ (0.738) \\
contradictory & 12 & $0.416 \pm 0.020$ (0.343) & $0.362 \pm 0.051$ (0.380) \\
\hline
\end{tabular*}
\end{table}

The factual/fluent split holds in every seed
(Table~\ref{tab:shap_seed_stability}). All seeds use the same 100 background
and 200 explained sentences (data seed 1), so the variation reflects model
seeds only. \texttt{chosen\_logprob} ranks first on the binary, entity,
relation and contradictory heads in all five seeds, and between 4th and 19th
on invented, unverifiable and subjective; \texttt{rank\_proxy} ranks 3rd to
11th on the binary, entity, relation and contradictory heads and 23rd to 42nd on invented, unverifiable and subjective. Pairwise Spearman
correlation between the 45-feature rankings of different seeds has a mean of
$0.94$ (binary), $0.92$ (entity), $0.94$ (relation), $0.93$ (contradictory),
$0.91$ (invented), $0.93$ (unverifiable) and $0.93$ (subjective), with a
minimum of $0.88$ (invented). This fixed sample differs from the per-seed
samples of the reference runs (Fig.~\ref{fig:shap_rank_compact}), so
individual ranks differ for some heads (e.g.\ \texttt{chosen\_logprob} on
unverifiable: 14 vs.\ 6), though the full rankings correlate at $>0.97$ per
head; the bootstrap 95\% confidence intervals in Table~\ref{tab:shap_seed_stability} resample
the 200 explained sentences of the reference seed on this fixed sample (1000 resamples). With clean
sentences added to the explained set, \texttt{rank\_proxy}'s split is
unchanged but \texttt{chosen\_logprob} also ranks first on invented and
unverifiable (Table~\ref{tab:shap_balanced}), so its contrast is specific to
explaining hallucinated sentences.

\begin{table}[!t]
\centering
\scriptsize
\setlength{\tabcolsep}{2pt}
\caption{SHAP Rank with a Balanced Explained Set (100 Hallucinated, 100 Clean). $\rho$ Is the Spearman Correlation with the Hallucinated-Only Run}
\label{tab:shap_balanced}
\begin{tabular*}{\columnwidth}{@{\extracolsep{\fill}}lccccc}
\hline
Head & $\rho$ & \texttt{chosen\_} & \texttt{rank\_} & \texttt{h\_} & \texttt{h\_} \\
 & & \texttt{logprob} & \texttt{proxy} & \texttt{alts} & \texttt{overall} \\
\hline\hline
binary        & 0.993 & 1 & 11 & 3 & 2 \\
entity        & 0.996 & 1 & 3  & 2 & 5 \\
relation      & 0.994 & 1 & 7  & 3 & 2 \\
contradictory & 0.992 & 1 & 5  & 2 & 3 \\
invented      & 0.983 & 1 & 29 & 2 & 3 \\
unverifiable  & 0.992 & 1 & 23 & 2 & 7 \\
subjective    & 0.972 & 4 & 36 & 1 & 2 \\
\hline
\end{tabular*}
\end{table}

\begin{table*}[!t]
\centering
\scriptsize
\setlength{\tabcolsep}{3pt}
\caption{SHAP Rank Stability Across Five Seeds on One Fixed Sentence Sample (Rank of 45; 1 = Most Important). Reference Seed: Binary Seed 2 and Multi-Label Seed 4 on This Sample, Which Differs from the Sample in Fig.~\ref{fig:shap_rank_compact}. Bootstrap 95\% Confidence Intervals (1000 Resamples) Are Given for \texttt{chosen\_logprob} and \texttt{rank\_proxy} Only}
\label{tab:shap_seed_stability}
\begin{tabular*}{\textwidth}{@{\extracolsep{\fill}}llcccccccccc}
\hline
 & & & \multicolumn{5}{c}{Model seed} & & & & \\
\cline{4-8}
Head & Feature & \stackhead{Reference\\seed} & 1 & 2 & 3 & 4 & 5 & Min & Median & Max & \stackhead{95\% confidence\\interval} \\
\hline\hline
Binary & \texttt{chosen\_logprob} & 1 & 1 & 1 & 1 & 1 & 1 & 1 & 1 & 1 & [1, 2] \\
 & \texttt{rank\_proxy} & 10 & 10 & 10 & 10 & 9 & 8 & 8 & 10 & 10 & [7, 12] \\
 & \texttt{h\_alts} & 3 & 3 & 3 & 3 & 5 & 6 & 3 & 3 & 6 & -- \\
 & \texttt{h\_overall} & 2 & 2 & 2 & 2 & 2 & 2 & 2 & 2 & 2 & -- \\
\hline
Entity & \texttt{chosen\_logprob} & 1 & 1 & 1 & 1 & 1 & 1 & 1 & 1 & 1 & [1, 1] \\
 & \texttt{rank\_proxy} & 3 & 5 & 3 & 3 & 3 & 4 & 3 & 3 & 5 & [3, 4] \\
 & \texttt{h\_alts} & 2 & 2 & 2 & 2 & 2 & 2 & 2 & 2 & 2 & -- \\
 & \texttt{h\_overall} & 5 & 4 & 5 & 5 & 5 & 5 & 4 & 5 & 5 & -- \\
\hline
Relation & \texttt{chosen\_logprob} & 1 & 1 & 1 & 1 & 1 & 1 & 1 & 1 & 1 & [1, 1] \\
 & \texttt{rank\_proxy} & 7 & 11 & 7 & 5 & 7 & 7 & 5 & 7 & 11 & [6, 11] \\
 & \texttt{h\_alts} & 3 & 2 & 3 & 3 & 3 & 2 & 2 & 3 & 3 & -- \\
 & \texttt{h\_overall} & 2 & 3 & 2 & 2 & 2 & 3 & 2 & 2 & 3 & -- \\
\hline
Contradictory & \texttt{chosen\_logprob} & 1 & 1 & 1 & 1 & 1 & 1 & 1 & 1 & 1 & [1, 1] \\
 & \texttt{rank\_proxy} & 5 & 5 & 5 & 5 & 5 & 5 & 5 & 5 & 5 & [5, 5] \\
 & \texttt{h\_alts} & 2 & 3 & 4 & 4 & 2 & 3 & 2 & 3 & 4 & -- \\
 & \texttt{h\_overall} & 3 & 2 & 3 & 2 & 3 & 2 & 2 & 2 & 3 & -- \\
\hline
Invented & \texttt{chosen\_logprob} & 4 & 19 & 6 & 11 & 4 & 4 & 4 & 6 & 19 & [4, 6] \\
 & \texttt{rank\_proxy} & 37 & 28 & 24 & 25 & 37 & 27 & 24 & 27 & 37 & [32, 41] \\
 & \texttt{h\_alts} & 1 & 1 & 2 & 1 & 1 & 2 & 1 & 1 & 2 & -- \\
 & \texttt{h\_overall} & 2 & 2 & 1 & 2 & 2 & 1 & 1 & 2 & 2 & -- \\
\hline
Unverifiable & \texttt{chosen\_logprob} & 6 & 11 & 17 & 4 & 6 & 15 & 4 & 11 & 17 & [2, 10] \\
 & \texttt{rank\_proxy} & 24 & 24 & 23 & 24 & 24 & 29 & 23 & 24 & 29 & [22, 27] \\
 & \texttt{h\_alts} & 1 & 2 & 1 & 1 & 1 & 1 & 1 & 1 & 2 & -- \\
 & \texttt{h\_overall} & 9 & 9 & 9 & 7 & 9 & 16 & 7 & 9 & 16 & -- \\
\hline
Subjective & \texttt{chosen\_logprob} & 9 & 11 & 11 & 5 & 9 & 10 & 5 & 10 & 11 & [5, 17] \\
 & \texttt{rank\_proxy} & 40 & 36 & 28 & 38 & 40 & 42 & 28 & 38 & 42 & [34, 43] \\
 & \texttt{h\_alts} & 2 & 1 & 3 & 1 & 2 & 1 & 1 & 1 & 3 & -- \\
 & \texttt{h\_overall} & 1 & 2 & 1 & 3 & 1 & 2 & 1 & 2 & 3 & -- \\
\hline
\end{tabular*}
\end{table*}

\paragraph{LIME localization across seeds}
LIME localization varies modestly across seeds. Each model seed is
evaluated on its own targeted set (500 hallucinated test sentences, of which
those with an annotated \texttt{<delete>} span are evaluable); for the
reference run (binary seed 2) the targeted set reproduces the binary-head result in Table~\ref{tab:lime_span_binary} ($N = 205$,
mean $0.7752$). On the binary head, scored against all annotated spans, mean
token-AUC is $0.74 \pm 0.02$ across five model seeds (per-seed median $0.72$
to $0.90$; Table~\ref{tab:lime_seed_auc}) and changes by at most $0.02$ across
LIME random seeds (Table~\ref{tab:lime_randomseed}). The label-specific heads
(Table~\ref{tab:lime_type_auc}) are scored only against spans inside their own
type's tag, so their $N$ is smaller than in the lower block of
Table~\ref{tab:lime_span_binary}, which uses a larger per-label sample and the
full span mask; the per-type results cover entity, relation and contradictory only.
Standard deviations are population standard deviations over seeds.

\begin{table}[!t]
\centering
\scriptsize
\setlength{\tabcolsep}{2pt}
\caption{LIME Token-AUC per Model Seed, Binary Head (Mean $\pm$ Population Standard Deviation over Five Seeds)}
\label{tab:lime_seed_auc}
\begin{tabular*}{\columnwidth}{@{\extracolsep{\fill}}lccccc}
\hline
 & & \multicolumn{2}{c}{Signed} & \multicolumn{2}{c}{$|\mathrm{coef}|$} \\
\cline{3-4}\cline{5-6}
Seed & $N$ & Mean & Median & Mean & Median \\
\hline\hline
1 & 231 & 0.714 & 0.716 & 0.735 & 0.762 \\
2 & 205 & 0.775 & 0.900 & 0.773 & 0.868 \\
3 & 214 & 0.762 & 0.815 & 0.740 & 0.791 \\
4 & 222 & 0.722 & 0.767 & 0.730 & 0.776 \\
5 & 211 & 0.727 & 0.824 & 0.765 & 0.847 \\
\hline
All & & \multicolumn{2}{c}{$0.740 \pm 0.024$} & \multicolumn{2}{c}{$0.749 \pm 0.017$} \\
\hline
\end{tabular*}
\end{table}

\begin{table}[!t]
\centering
\scriptsize
\setlength{\tabcolsep}{2pt}
\caption{LIME Token-AUC Across Five Model Seeds (Mean $\pm$ Population Standard Deviation). Label-Specific Heads, Scored on Their Own Type (Binary Head in Table~\ref{tab:lime_seed_auc}); The Last Column Is the Median of the Reference Run with LIME Seed 42 (Signed)}
\label{tab:lime_type_auc}
\begin{tabular*}{\columnwidth}{@{\extracolsep{\fill}}lcccc}
\hline
Head & Signed & $|\mathrm{coef}|$ & $N$ per seed & \stackhead{Reference-run\\median (seed 42)} \\
\hline\hline
entity        & $0.785 \pm 0.015$ & $0.792 \pm 0.029$ & 99--111  & 0.861 \\
relation      & $0.720 \pm 0.029$ & $0.747 \pm 0.043$ & 83--107  & 0.697 \\
contradictory & $0.467 \pm 0.073$ & $0.428 \pm 0.052$ & 12--17   & 0.453 \\
\hline
\end{tabular*}
\end{table}

\begin{table}[!t]
\centering
\scriptsize
\setlength{\tabcolsep}{2pt}
\caption{Sensitivity of LIME Mean Token-AUC (Signed) to the LIME Random Seed, Reference Models}
\label{tab:lime_randomseed}
\begin{tabular*}{\columnwidth}{@{\extracolsep{\fill}}lcccc}
\hline
Head & Seed 42 & Seed 7 & Seed 99 & Range \\
\hline\hline
binary        & 0.775 & 0.784 & 0.776 & 0.009 \\
entity        & 0.773 & 0.766 & 0.757 & 0.016 \\
relation      & 0.677 & 0.696 & 0.688 & 0.019 \\
contradictory & 0.348 & 0.353 & 0.354 & 0.006 \\
\hline
\end{tabular*}
\end{table}

\subsection{Out-of-Distribution Evaluation on FavaBench}
\label{sec:crossllm}

All preceding results in Section~\ref{sec:results_full} are in-distribution: the classifier is
trained and evaluated on sentences from FAVA's synthetic
corpus~\cite{fava2024}, in which ChatGPT paraphrases Wikipedia passages
and ChatGPT and GPT-4 insert the errors, with Llama 3.1 8B Instruct~\cite{grattafiori2024llama3} supplying
the log-probability features at both training and test time. To characterise how the approach behaves
outside this regime, we evaluate the trained binary and multi-label
checkpoints directly on FavaBench, the human-annotated benchmark
released alongside FAVA~\cite{fava2024}, using its publicly available
\texttt{annotations.json} release (460 passages, 4{,}343 sentences
after the same sentence-level tokenization used throughout this
work). Critically, FavaBench's
responses are naturally generated by ChatGPT and Llama-2, whereas the
training sentences are Wikipedia passages into which ChatGPT and GPT-4
inserted errors~\cite{fava2024}. This evaluation therefore keeps the
scoring model fixed but changes the source and style of the text being
scored, a distribution shift the classifier never sees during training.

Binary detection (reference checkpoint, seed 2) falls from $0.9300$ to $0.5897$ AUC-ROC and from
$0.879$ to $0.412$ F1 (both rows reported together in
Table~\ref{tab:favabench-baselines} below) -- only marginally above
chance on AUC-ROC -- with recall remaining high ($0.884$) while
precision collapses ($0.269$), indicating the classifier defaults to
flagging most sentences as hallucinated once the log-probability
features it relies on no longer carry their in-distribution meaning.
The gap between high recall and low precision is also consistent with a shift in label priors: 57.7\%
of sentences in the training corpus are hallucinated, versus 24.4\% on
FavaBench, so a classifier calibrated to the training base rate is
expected to over-predict the positive class once evaluated on a
benchmark where hallucinated sentences are a minority, independent of
whether its features still carry a useful ranking signal.
Multi-label performance (macro-AUC $0.8965\to0.549$, seed 4) is uneven across
types rather than uniformly collapsed, as Table~\ref{tab:crossllm_types}
reports.

\begin{table}[!t]
\centering
\caption{Per-Type Transfer to FavaBench. F1 uses per-type decision
thresholds selected by maximising F1 on the in-distribution validation
fold; no FavaBench data was used in threshold selection.}
\label{tab:crossllm_types}
\begin{tabular}{lcc}
\hline
Type & AUC-ROC & F1 \\
\hline\hline
invented        & 0.643 & 0.126 \\
unverifiable    & 0.599 & 0.034 \\
entity          & 0.536 & 0.159 \\
relation        & 0.520 & 0.022 \\
subjective      & 0.507 & 0.000 \\
contradictory   & 0.488 & 0.026 \\
\hline
Overall (macro) & 0.549 & 0.061 \\
\hline
\end{tabular}
\end{table}

Invented shows the strongest transfer (AUC $0.643$), consistent with
this paper's span-length mechanism (Section~\ref{sec:validity},
Section~\ref{sec:discussion}): fabricated content tends to produce
locally anomalous log-probabilities regardless of which model
generated it, so some of that signal survives the change in text
source. Contradictory, subjective, and relation -- the types that
already relied most heavily on whole-distribution features
(\texttt{h\_overall}) or on subtle single-token substitutions rather
than on a locally anomalous token -- fall to chance or below,
indicating that whatever signal they carry in-distribution does not
transfer once the text distribution changes. Relation's collapse is compounded by an even sharper prior
shift than the binary case: relation-type errors are present in $11.6\%$ of
all sentences of the training corpus but under $1\%$ of FavaBench sentences, so the
classifier's learned relation prior alone is enough to produce far
more false positives than true positives for this type, independent
of any change in its underlying features. The F1 column shows the drop more
sharply: the
multi-label macro-average F1 falls from $0.568$ in-distribution to
$0.061$ on FavaBench, a ninefold drop, even at each type's own
validation-optimal threshold, with subjective reaching zero entirely.
Those
thresholds themselves are informative -- $0.18$--$0.39$ across the six
types, well below the $0.505$ used for the binary head -- meaning the
model is systematically underconfident on FavaBench even where it
retains some ranking signal (Table~\ref{tab:crossllm_types}'s AUC-ROC
column). Optimal thresholding still leaves F1 near zero, so the drop is a
feature problem, not a calibration problem: no threshold recovers
usable precision once the scored text comes from a different
distribution. We treat the FavaBench result as a boundary condition on the
present approach rather than a limitation specific to attribution:
the finding concerns detection transfer, and we do not evaluate SHAP
or LIME attribution itself on FavaBench, since a classifier operating
at chance level has no meaningful prediction left to attribute.

This FavaBench result is not offered as a comparison against
FAVA's, FRED's, or PFME's own reported FavaBench numbers
(Table~\ref{tab:favabench-baselines}): those methods are
evaluated within their own setups, whereas this evaluation deliberately
applies a classifier trained on synthetic, error-inserted text to
naturally generated responses, a harder setting. We report it instead as a direct, honest measurement
of how far the present feature family generalises outside its
training regime, and as motivation for log-probability features that
are robust to shifts in the text distribution -- a
direction we return to in Section~\ref{subsec:limitations}.

\subsection{Published Results on the FAVA Dataset}
\label{sec:favabench-baselines}

To place the in-distribution and FavaBench results in context,
Table~\ref{tab:favabench-baselines} surveys results reported on
FAVA-derived data by other methods, alongside this paper's own
numbers, marking which of FavaBench (the small human-annotated
benchmark) and FAVA's much larger synthetic corpus each row actually
uses. FAVA's own paper and this paper's FavaBench row
(Section~\ref{sec:crossllm}) train on the synthetic corpus and
evaluate on FavaBench; HALT evaluates on FavaBench alone (via its
FAVA-Annotations subset); FRED, PFME, and
this paper's in-distribution row (Binary and Multi-Label
Classification, above) use the synthetic corpus alone, never touching
FavaBench.

\begin{table*}[t]
\centering
\caption{Results Reported by Other Methods on FAVA-Derived Evaluation Data}
\label{tab:favabench-baselines}
\footnotesize
\renewcommand{\arraystretch}{1.3}
\begin{tabular}{|P{1.55cm}|P{1.35cm}|P{1.85cm}|c|c|P{1.45cm}|P{1.45cm}|P{1.35cm}|P{1.9cm}|}
\hline
\textbf{Method} &
\textbf{Model Type} &
\textbf{Task / Metric} &
\textbf{On FavaBench?} &
\textbf{On FAVA?} &
\textbf{Overall F1} &
\textbf{Binary F1} &
\textbf{FLOPs} &
\textbf{Notes} \\
\hline

FAVA~\cite{fava2024} &
Fine-tuned LLM (Llama-2-7B) &
Binary + fine-grained (6 types) &
Yes &
Yes &
48.1 (ChatGPT) / 47.2 (Llama2-Chat) &
79.6 (ChatGPT) / 80.3 (Llama2-Chat) &
$\sim$1.68 T / response\textsuperscript{\dag} &
Trained on FAVA's synthetic corpus, evaluated on FavaBench. \\
\hline

FRED~\cite{tan2025fred} &
Fine-tuned LLM (Phi-4, 14B) &
Binary + fine-grained (6 types) &
No &
Yes &
79.8 &
92.1 &
$\sim$3.66 T / response\textsuperscript{\dag} &
Split size not stated; F1 is from FRED's own evaluation on FAVA. \\
\hline

PFME~\cite{deng2024pfme} &
LLM pipeline (Llama3-8B, prompted + retrieval) &
Binary + fine-grained (6 types), 500-example subset &
No &
Yes &
30.9 (OA)\textsuperscript{*} &
69.6 &
$\gtrsim$15 T / response\textsuperscript{\ddag} &
Partial lower bound; excludes the undisclosed-size segmentation call. \\
\hline

HALT~\cite{shapiro2026halt} &
RNN (5-layer BiGRU, $\sim$5M params) &
Binary only &
Yes &
No &
N/A &
77.9 (AUC-ROC: 0.613) &
$\sim$243 M / sentence\textsuperscript{\dag} &
Binary only, no per-type task; class-balanced macro-F1 61.6. \\
\hline

This work (in-distribution) &
RNN (BiGRU/GRU family, $\sim$431K params) &
Binary + fine-grained (6 types) &
No &
Yes &
56.8 (AUC-ROC: 0.897) &
87.9 (AUC-ROC: 0.930) &
$\sim$19.5 M / sentence &
F1 at validation-optimal thresholds. \\
\hline

This work (FavaBench, out-of-distribution) &
RNN (BiGRU/GRU family, $\sim$431K params) &
Binary + fine-grained (6 types) &
Yes &
Yes &
6.1 (AUC-ROC: 0.549) &
41.2 (AUC-ROC: 0.590) &
$\sim$19.5 M / sentence &
Trained on FAVA's synthetic corpus, evaluated on FavaBench; F1 at validation-optimal thresholds. \\
\hline

\end{tabular}
\end{table*}

FAVA, FRED, and this paper report F1 using the same
per-type-precision/recall/F1-averaged-across-six-types methodology;
for PFME, the overall figure (\textsuperscript{*}) is its reported overall accuracy (OA)~\cite{deng2024pfme}, not an F1.
HALT reports AUROC and a binary F1, but performs no fine-grained
per-type classification, so its F1 is not on the same per-type-averaged
basis as the other rows. None of these rows form a single ranked
comparison: methods evaluated on FavaBench are not comparable to
those evaluated on FAVA's synthetic corpus, so Table~\ref{tab:favabench-baselines}
is a survey rather than a leaderboard. The FLOPs column is likewise not
a like-for-like comparison -- the transformer-based rows are per
response, the two recurrent rows are per sentence, and PFME's figure
reflects a multi-call LLM-plus-retrieval pipeline, while ours reflects
a single forward pass through a 431K-parameter classifier -- but it is the only compute-cost
measure reported for every row, since none of FAVA, FRED, PFME, or
HALT's papers report wall-clock latency or throughput for their
methods. How each FLOPs figure is obtained is described in
Appendix~\ref{app:flops}.

\section{Discussion}
\label{sec:discussion}

\subsection{Is Instance-Level Attribution Achievable?}

Several independent pieces of evidence suggest the answer is yes. The
binary classifier substantially exceeds the length-only confound
baseline established in Section~\ref{sec:validity} ($0.9265$ vs.\
$0.5176$), confirming that what SHAP and LIME are attributing is
genuine token-level logprob structure rather than an artefact
correlated with sentence length. More directly relevant to the
instance-level claim itself, SHAP's divergence from plain gradient
attribution is not noise: if SHAP's per-label feature rankings
(Section~\ref{sec:shap_multilabel}) were arbitrary, there would be no reason for \texttt{rank\_proxy} to locate the same
factual/fluent boundary across five seeds and across explained sets, nor for
that boundary to subsequently predict, via a completely separate analysis (LIME
span localization, Section~\ref{sec:lime_span}), which error types can and
cannot be localised to specific tokens. The evidence is strongest for
\texttt{rank\_proxy}, whose split is stable across seeds, across explained sets,
and visible (more weakly) under LIME. \texttt{chosen\_logprob}'s contrast holds
across seeds under SHAP but not under LIME or when clean sentences are in the
explained set, so we do not rest the argument on it
(Section~\ref{sec:agreement}). Two attribution methods with different
mechanisms agreeing on where \texttt{rank\_proxy} matters, and on how well
different error types localise, is considerably stronger evidence of a real,
recoverable mechanism than any single analysis alone. This agreement cannot be
taken for granted, since post hoc explanation methods often disagree on the
same prediction~\cite{krishna2024disagreement}. The feature ablation
(Table~\ref{tab:ablation}) and the gradient attribution
(Figure~\ref{fig:grad_binary_group}) bear on a related but narrower
question: whether the log-probability difference vector is doing real
work. When both encodings are available, the classifier relies on the
differences far more than on the raw top-20 values (per-feature mean
gradient $1.8\times$ higher), but the differences are a linear function
of those raw values and the ablation differences are within
seed-to-seed variation. The evidence supports the difference vector as
the encoding the classifier
prefers to read, not as a source of signal beyond what the raw top-20
already contain.

\subsection{The Span-Length Mechanism: Where Attribution Holds Up and Where It Breaks Down}

The central organising finding of this paper is that logprob-based
detection and attribution power scales with hallucination
\textit{span length}, not with the factual/soft distinction originally
hypothesised (Section~\ref{sec:methods}). This single mechanism ties
together three results that would otherwise look unrelated: the
multi-label AUC ordering, the SHAP feature split, and which errors
LIME can and cannot localise.

Entity and relation are near-universally single-word substitutions
(median span 1; Table~\ref{tab:span_length}), while the remaining
four types span full clauses (13--19 words). A one-word substitution
leaves the rest of the sentence fluent, so the aggregate logprob
signal over the whole sequence is diluted by many unaffected tokens.
This is consistent with relation sitting at the bottom of the per-label
AUC ranking and entity below the three longest-span types
(Table~\ref{tab:multilabel_best}), and with
unverifiable and subjective -- despite being ``soft" error types --
ranking third and fifth rather than last, consistent with their
long spans.

The same distinction reappears, independently, in the SHAP feature
split. A single substituted word is locally atypical: the model
assigns it an anomalous \texttt{rank\_proxy}, which is among the top five SHAP
features for entity and contradictory (Table~\ref{tab:shap_top5}) and ranks 6th
for relation (Fig.~\ref{fig:shap_rank_compact}).
A fluent, multi-word fabrication (invented, unverifiable) contains no
single anomalous token -- each word is individually plausible given its
local context -- so \texttt{rank\_proxy}'s importance falls sharply (rank
33 to 45 of 45 in the reference run, 23 to 42 across five seeds, against 3 to
11 for entity, relation and contradictory). The model instead falls back on
distributional-shape features (\texttt{h\_alts}, \texttt{h\_overall}) that
aggregate uncertainty across the whole distribution rather than flagging one
position. \texttt{chosen\_logprob} moves in the same direction under SHAP on
hallucinated sentences (rank 4 to 19 across five seeds for invented,
unverifiable and subjective, against rank 1 for entity, relation and
contradictory in every seed), but this part of the split is weaker: it
disappears when clean sentences are added to the explained set, and LIME ranks
\texttt{chosen\_logprob} first on every type head, as plain gradient attribution
does. The robust part of the split is therefore \texttt{rank\_proxy} and the rise
of the entropy features. Plain gradient attribution cannot see this
distinction (Section~\ref{sec:grad_binary}), since gradients measure local
sensitivity, which remains nonzero for \texttt{chosen\_logprob} regardless of
whether that sensitivity corresponds to a genuine shift away from the training
distribution.

Span length also determines which errors LIME can and cannot
localise. Point-substitution errors give LIME a single position
whose removal sharply changes the prediction, producing high
median token-AUC (entity $0.91$, relation $0.93$). Contradictory
errors are distributed across a full clause (median 18 tokens in the
evaluable subset); no single perturbed token resolves the
contradiction, so LIME's coefficients spread diffusely and
localisation collapses to chance ($0.56$ median AUC), despite the
sentence-level classifier detecting contradictory sentences about as
reliably as entity ones ($0.9003$ vs.\ $0.8979$ AUC). The
label-specific contradictory head confirms this independently: its
LIME ranking actively \textit{inverts} (ratio $0.29\times$), because
its highest-ranked distributional feature, \texttt{h\_overall} (second
after \texttt{chosen\_logprob} in Table~\ref{tab:shap_top5}), is a whole-distribution statistic
that a single-token perturbation barely moves -- masking one word can
leave the aggregate distributional signal the head actually relies on
essentially unchanged, or even shift it in the wrong direction. The
SHAP feature identity, the LIME localisation collapse, and the
label-specific inversion all point to the same underlying fact:
contradictory detection operates on a sequence-global mechanism that
has no single token to point to.

One comparison resists the span-length account and is worth stating
plainly rather than smoothing over: entity and relation share an
identical median span length (1 word) yet differ in AUC by $0.058$
($0.8979$ vs.\ $0.8397$), a larger gap than several other adjacent
comparisons in Table~\ref{tab:multilabel_best}. A plausible
explanation, consistent with Table~\ref{tab:shap_top5}, where \texttt{rank\_proxy} is in the entity head's top five but not the relation head's, is lexical class: relational errors often
substitute common prepositions or verbs, whose alternative-token
probabilities are less anomalous than a substituted named entity even
at equal span length, making the point substitution itself
intrinsically harder to detect. We have not tested this explanation
directly (Section~\ref{subsec:limitations}), so it should be read as
the most plausible account given the available evidence rather than
a confirmed finding.

A further, practically important nuance concerns what attribution is
useful \textit{for}. Section~\ref{sec:lime_span} found that false
negatives -- sentences the binary classifier scores incorrectly --
have \textit{higher} median token-AUC under LIME ($0.94$) than true positives
($0.88$), and about the same under SHAP ($0.86$ against $0.89$). The methods continue to isolate the genuinely hallucinated span
even when the classifier's own scalar output is wrong, because the
span tokens remain the most locally diagnostic positions in the
sentence regardless of whether that diagnostic signal proved
sufficient to flip the binary decision. This partially decouples the
value of the attribution from the correctness of the prediction it
explains: a human reviewer consulting LIME's highlighted span may
still be pointed to the right words even on a sentence the classifier
gets wrong, which matters for using this framework as a triage aid
rather than as a standalone verdict.

\subsection{Comparison to HALT's Own Attribution}

HALT's own attribution analysis~\cite{shapiro2026halt} is, in
mechanism, close to our plain gradient reference method
(Section~\ref{sec:grad_binary}): both compute gradient-based
sensitivity and aggregate it, HALT across HUB's validation split,
ours (as a reference point) across 500 sentences for the binary head and 300 per type head. Our
results give a direct demonstration of what that kind of aggregation
can hide. Plain gradient attribution ranks \texttt{chosen\_logprob}
first for every label without exception (Table~\ref{tab:grad_binary_top}
for the binary head; the per-label gradient rankings, on 300 balanced test sentences per type head, are not tabulated), which would suggest a single, uniform
detection mechanism across all six hallucination types. Only by (a)
switching to SHAP, which measures distributional shift rather than
local sensitivity, and (b) evaluating per-label rather than in
aggregate, does the factual/fluent split in
Section~\ref{sec:shap_multilabel} become visible at all. This is not
a claim that HALT's own dataset-level analysis is wrong -- their
aggregate conclusions about which of their 25 features matter on
average are a different, valid question -- but it is direct evidence
for this paper's central methodological premise: dataset-level
attribution can obscure a mechanism that only appears once individual
instances or labels are examined separately. HALT's dataset-level gradient $\times$ input ranking also places H$_{\text{alts}}$, RankProxy and H$_{\text{overall}}$ among its top ten features~\cite{shapiro2026halt}, which matches the entropy and \texttt{rank\_proxy} features that our per-label SHAP analysis surfaces.

\subsection{Limitations}
\label{subsec:limitations}

The span-localization evaluation (Section~\ref{sec:lime_span}) has
limited coverage: only 205 of 500 sampled hallucinated sentences
($41\%$) are evaluable, unverifiable and subjective errors almost never
carry a \texttt{<delete>} span inside their own tag, and the contradictory type specifically yields only
$N=11$ evaluable sentences in the binary-head breakdown
(Table~\ref{tab:lime_span_binary}) -- enough to see a clear,
mechanistically-corroborated signal (chance-level localisation,
confirmed independently by the label-specific head's inversion), but
too few to support fine-grained claims within the contradictory
category itself. The entity/relation residual gap noted above is our
best available explanation given the evidence at hand, not a directly
tested one; isolating lexical class from span length would require
either a dataset with more independent variation between the two or
a targeted ablation we did not run. All results are drawn from a
single dataset (FAVA) and a single scoring model
(Llama 3.1 8B Instruct); whether the span-length mechanism, the SHAP
feature split, or the localisation results generalise to other
datasets, scoring models, or decoding settings is untested; the FavaBench result (Section~\ref{sec:crossllm}) makes
features robust to shifts in the text distribution a necessary next step,
and a matched RAGTruth~\cite{niu2024ragtruth} comparison with HALT-L is deferred to future work. Reference attributions come from one checkpoint per task (binary seed 2,
multi-label seed 4); five-seed stability of the SHAP rankings is reported in
Table~\ref{tab:shap_seed_stability}. SHAP and LIME feature rankings correlate at $0.75$ to $0.89$ per
head but differ on \texttt{chosen\_logprob} for the fluent types, and the
contradictory localization comparison between SHAP and LIME rests on 12
sentences. Finally,
LIME's local linear surrogate is a coarse approximation whose
reliability on longer or more syntactically complex spans has not
been separately characterised beyond the aggregate token-AUC results
already reported. Token-AUC against annotated spans measures
plausibility, i.e.\ agreement with the error spans recorded when
the errors were inserted~\cite{fava2024}, which is distinct from faithfulness to the classifier's computation~\cite{jacovi2020towards};
removal-based tests such as ERASER's comprehensiveness and
sufficiency~\cite{deyoung2020eraser} would complement it.

\section{Conclusion}
\label{sec:conclusion}

This paper asked whether a hallucination detector's own predictions
can be explained at the level of an individual response's own
tokens, rather than only in aggregate across a dataset. Building on
HALT's log-probability feature family~\cite{shapiro2026halt}, we
trained a lightweight recurrent classifier -- augmented with a
compact log-probability difference vector encoding distributional shape -- on
FAVA~\cite{fava2024}, a sentence-level, span-annotated hallucination
benchmark, achieving
$0.9265$ AUC-ROC on binary hallucination detection and $0.8952$
macro-AUC across six fine-grained hallucination types (five-seed means), with a
length-only classifier ruling out sentence length as a confound
(Section~\ref{sec:validity}). Treating this classifier's accuracy as
a validity check rather than an end in itself, we applied SHAP and
LIME directly to it, each at both the feature level and the token level, to obtain \textit{instance-level}, token-level
attributions -- something no prior logprob-based method, including
HALT's own dataset-level Gradient$\times$Input analysis, provides.

The questions posed in the Introduction have concrete
answers. First, instance-level attribution is achievable: the SHAP feature split (most
robustly \texttt{rank\_proxy}, which is stable across five seeds and visible
under LIME) and a separate LIME span-localization evaluation against FAVA's
ground-truth annotations point to the same underlying split, and token-level
SHAP gives comparable localization, which is stronger evidence of a real,
recoverable mechanism than any single analysis could provide on its own. Second, where that explanation
holds up and where it breaks down is governed by a single,
identifiable variable: hallucination span length, not the
factual/soft distinction we originally hypothesised. Point
substitutions (entity, relation) are typically one word, are locally
atypical, and are exactly the errors LIME localises well (median
token-AUC $0.91$ and $0.93$ against ground-truth spans). Distributed,
clause-level errors (contradictory) are detected reliably at the
sentence level but cannot be localised to a single token (median
token-AUC $0.56$, confirmed independently by an inverted ranking on
the label-specific contradictory head), because the underlying signal
is a whole-distribution property rather than a positional one.

Third, hallucinated and clean sentences do yield distinguishable
attribution patterns, at the feature level rather than the token level
(Section~\ref{sec:lime_findings}): LIME's peak coefficient is
$1.36\times$ higher for hallucinated than for clean sentences on the
binary head, and $2.6\times$ to $7.5\times$ higher for positive than
negative examples on the label-specific heads, on small samples of
100 and 60 sentences respectively.

The practical implication follows directly from this split. Where a
hallucination is a point substitution, this framework identifies the
specific word a human reviewer should verify, and continues to do so
even on sentences the classifier itself misclassifies, since attribution
quality is partially decoupled from prediction correctness
(Section~\ref{sec:discussion}). Where a hallucination is a distributed,
whole-sentence fabrication or contradiction, the same framework can
still flag the sentence but cannot yet point to the responsible span
-- a limitation to communicate honestly rather than paper over, since
mistaking sentence-level detection for token-level explanation in
exactly the cases where it fails would be worse than not offering
token-level attribution at all. As with the underlying detector, this
framework is best understood as a triage and localisation aid, not a
standalone verdict on factual correctness.

The limitations discussed in Section~\ref{subsec:limitations} point
directly to future work: testing whether the residual entity/relation
gap is genuinely attributable to lexical class rather than span
length alone; extending span-localization coverage beyond
paired-annotation types; and evaluating whether the span-length
mechanism, the SHAP feature split, and the localisation results
reported here generalise across other datasets, scoring models,
and decoding settings -- including a fair, matched comparison against
HALT-L on RAGTruth, deferred here specifically because HALT-L's
reported FAVA result was obtained in a response-level setting with a
different training mix, not directly comparable to the sentence-level, in-distribution
results reported throughout this paper.

\bibliographystyle{IEEEtran}
\bibliography{references}

\appendix
\subsection{HaluEval QA: Confound Analysis}
\label{app:halueval}

Table~\ref{tab:halueval} documents the excluded HaluEval QA subset.

\begin{table}[!htbp]
\centering
\caption{HaluEval QA Confound Analysis (Not a Main Result)}
\label{tab:halueval}
\begin{tabular}{lcl}
\hline
Feature set & AUC-ROC & Note \\
\hline\hline
base\_vector    & $\approx 0.998$ & Trivial -- length confound \\
halt   & $\approx 0.998$ & Same confound affects all feature sets \\
\hline
\end{tabular}
\end{table}

HaluEval QA's correct answers are short extracted spans (mean 4.7
tokens) while its hallucinated answers are full, ChatGPT-generated
sentences (mean 16.7 tokens) -- a $3.5\times$ length ratio that
permits trivial classification by sentence length alone, independent
of any genuine hallucination signal, so it is excluded from all main
results and reported only as a documented negative result.

\subsection{FLOPs Estimation}
\label{app:flops}

None of FAVA, FRED, PFME,
or HALT report FLOPs, so the FLOPs column of
Table~\ref{tab:favabench-baselines} is this paper's own estimate for
every row except ``This work,'' where it is computed exactly from the
architecture described in Section~\ref{sec:methods}. We distinguish an
exact figure (no marker) from an estimate resting on one or two stated
assumptions (\textsuperscript{\dag}) and an estimate that is also a
partial lower bound, because at least one sub-component could not be
estimated (\textsuperscript{\ddag}).

For the transformer-based methods (FAVA, FRED, and the LLM calls
inside PFME), we use the standard forward-pass approximation
$\text{FLOPs} \approx 2N$ per token, where $N$ is the model's
parameter count -- a widely used heuristic from the scaling-laws
literature~\cite{kaplan2020scaling} that ignores attention's quadratic term (negligible at
these context lengths relative to the linear term) and counts a single
forward pass, not training. For the GRU-based methods (HALT and this
work), we use the exact, deterministic per-timestep cost of a GRU
layer, $2 \times 3 \times h \times (d_{in} + h)$ FLOPs per direction
(the factor of 3 for the reset, update, and candidate gates, and the
leading 2 converting multiply-accumulates to FLOPs), summed over
layers, directions, and timesteps. The cost of a GRU scales linearly
with sequence length, so the two recurrent models are compared per
sentence, on the same input; the transformer-based rows are per
response, using the response-length proxies described below.

\emph{This work} (exact): with hidden size $h=128$, 2 layers,
bidirectional, and a 45-dimensional input feature set
(Section~\ref{sec:methods}), a single sentence of average length
(22.85 tokens, Table~\ref{tab:dataset_stats}) costs
$\approx$19.5 MFLOPs. For reference, scaling by the dataset's own
sentences-per-response ratio (164,029 sentences over 30,073 responses,
Table~\ref{tab:dataset_stats}, $\approx$5.45 sentences/response) gives
$\approx$0.107 GFLOPs/response. This figure uses no cross-paper
assumptions, only the paper's own architecture and dataset statistics.

\emph{HALT} (estimated, two assumptions): HALT-L's architecture --
5-layer bidirectional GRU, hidden size 256, preceded by a LayerNorm and
a 2-layer GELU MLP projecting 25-dimensional input features to 128
dimensions~\cite{shapiro2026halt} -- costs $\approx$10.7 MFLOPs per
token (LayerNorm excluded). HALT's paper reports no overall response
length, only per-cluster averages in words, so we cost HALT-L on the
same average sentence as our own model (22.85 tokens; our one length
assumption), giving $\approx$243 MFLOPs per sentence, roughly
$12.5\times$ the cost of our classifier. We also assume the MLP's
hidden layer matches its output width of 128 (our one architecture
assumption, since the paper does not state it).

\emph{FAVA} (estimated lower bound): using FAVA's fine-tuned Llama-2-7B editor
(6.74B parameters) at $2N$ FLOPs/token and the mean response length of
FAVA's synthetic corpus ($\approx$125 tokens, measured with the
Llama~3.1 tokenizer), we estimate $\approx$1.68 TFLOPs/response. The estimate
excludes the retrieved reference context FAVA's pipeline also
conditions on, so it is a lower bound on FAVA's true inference cost.

\emph{FRED} (estimated): FRED's F1 figures in
Table~\ref{tab:favabench-baselines} are from FRED's own evaluation on
the FAVA dataset~\cite{tan2025fred}, so the same response-length
proxy ($\approx$125 tokens) applies here. At Phi-4's 14.7B parameters and
$2N$ FLOPs/token, this gives $\approx$3.66 TFLOPs/response. Token
counts are measured with the Llama~3.1 tokenizer; Llama-2 and Phi-4
tokenize slightly differently, so both figures are approximate.

\emph{PFME} (estimated, partial lower bound): PFME evaluates on a
500-example subset of FAVA's own synthetic corpus~\cite{deng2024pfme},
so the same length proxy applies. We can estimate two of PFME's three
pipeline stages: the detection-and-editing call
(Llama3-8B-Instruct, $2N$ FLOPs/token) and the retrieval-embedding step
(\texttt{gte-large-en-v1.5}, a public $\approx$434M-parameter model),
giving an order-of-magnitude figure of $\gtrsim$15 TFLOPs/response. The sentence-segmentation stage
uses \texttt{gpt-3.5-turbo-instruct}, whose parameter count OpenAI has
never disclosed, so it is excluded entirely; the figure is therefore a
partial lower bound and rests on more stacked assumptions (evidence-chunk
count and length, per-sentence invocation structure) than the other
four rows, so it should be read with less confidence than FAVA's,
FRED's, or HALT's estimates.

\end{document}